\documentclass[10pt,twocolumn,letterpaper]{article}

\usepackage[pagenumbers]{cvpr}

\usepackage{multirow}
\usepackage{colortbl} \usepackage{tikz} \usepackage{newtxmath}

\definecolor{cvprblue}{rgb}{0.21,0.49,0.74}
\usepackage[pagebackref,breaklinks,colorlinks,allcolors=cvprblue]{hyperref}

\newcommand{\papertitle}{SemiColon: Learning Colonoscopy Geometry and Materials from Rendered Supervision}
\newcommand{\pipeline}{SemiColon\xspace}

\newcommand{\ours}{DV-Colon\xspace}
\newcommand{\dv}{DV\xspace}
\newcommand{\vggto}{VGGT-$\Omega$\xspace}
\newcommand{\stv}{SpatialTrackerV2\xspace}
\newcommand{\cvd}{C3VD\xspace}

\newcommand{\absrel}{AbsRel\xspace}
\newcommand{\dthr}{$\delta_{1.25}$\xspace}
\newcommand{\fone}{F@1\xspace}

\newcommand{\pd}[3]{$#1$\,{\scriptsize[$#2$,\,$#3$]}}

\definecolor{rankone}{RGB}{150,210,155}
\definecolor{ranktwo}{RGB}{195,230,198}
\definecolor{rankthree}{RGB}{228,244,229}

\newcommand{\cmarrow}[1]{{\usefont{OMS}{cmsy}{m}{n}\char#1}}
\newcommand{\higherbetter}{\,\raisebox{\depth}{\scalebox{0.77}{\cmarrow{"22}}}}
\newcommand{\lowerbetter}{\,\raisebox{\depth}{\scalebox{0.77}{\cmarrow{"23}}}}

\newcommand{\pdt}[3]{$#1$ [$#2$, $#3$]}
\title{\papertitle}
\author{Romain Hardy$^{1}$ \quad Lucia Morris$^{1}$ \quad Andrea Dunn Beltran$^{1}$\\
Todd A. Brenner$^{1,2}$ \quad Tyler M. Berzin$^{1,2}$ \quad Pranav Rajpurkar$^{1}$\\[0.5em]
$^{1}$Harvard Medical School \quad $^{2}$Beth Israel Deaconess Medical Center}

\makeatletter
\renewcommand\paragraph{\@startsection{paragraph}{4}{\z@}{6pt \@plus 1pt \@minus 1pt}{-1em}{\normalfont\normalsize\bfseries}}
\makeatother

\begin{document}
\twocolumn[{\renewcommand\twocolumn[1][]{#1}\maketitle
\begin{center}
\includegraphics[width=\linewidth]{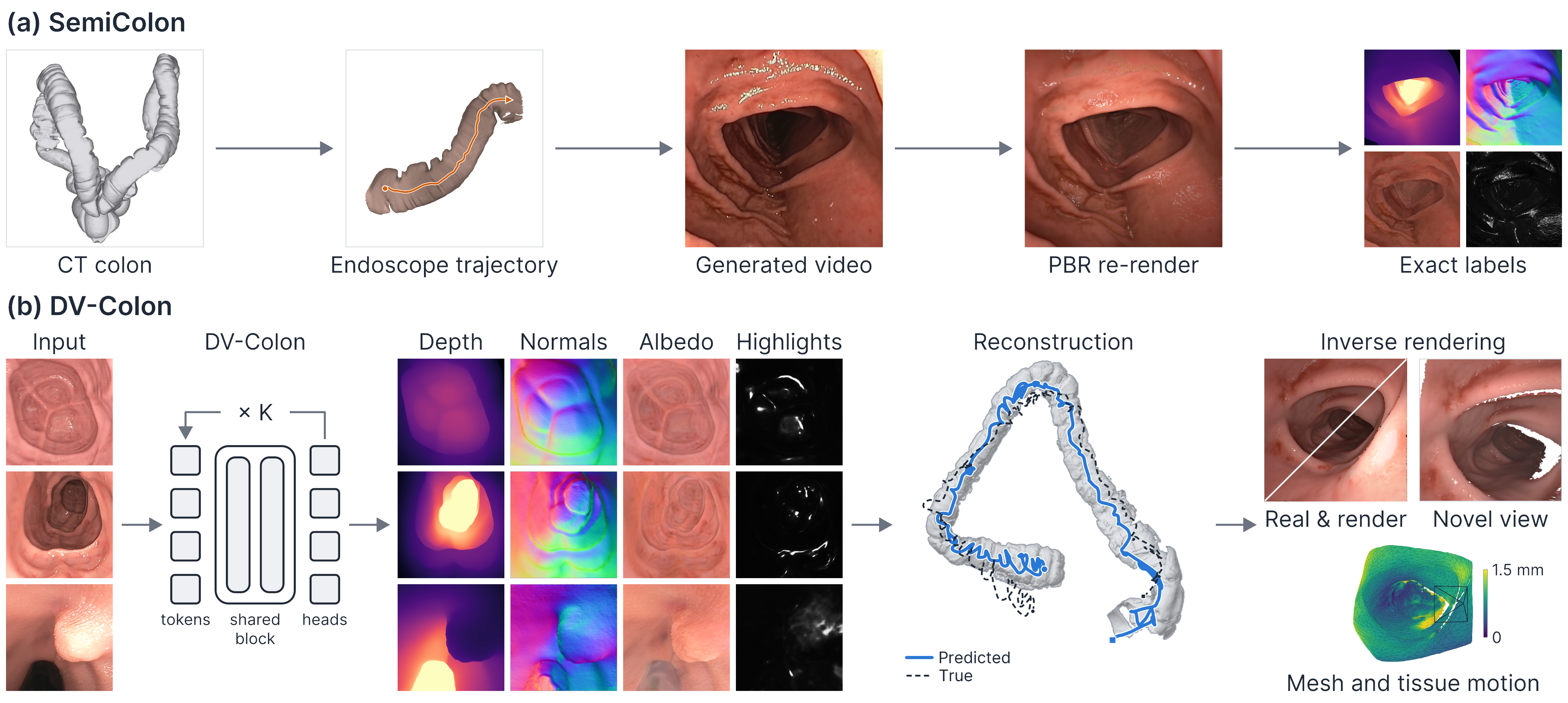}
\captionof{figure}{\textbf{Overview.}
(a) \pipeline simulates an endoscope trajectory in a colon segmented from CT, generates a realistic clip conditioned on its depth, and re-renders it with a fitted material, which gives exact depth, normal, albedo, and highlight labels. (b) \ours predicts depth, cameras, albedo, and highlights from monocular frames. \ours's predictions give a whole-video reconstruction and initialize inverse rendering of a deforming clip, which recovers the tissue motion. }
\label{fig:overview}
\vspace{0.5em}
\end{center}}]

\begin{abstract}
Existing geometry foundation models carry priors from natural scenes that transfer poorly to the colon, but real colonoscopy video lacks the ground-truth labels needed to adapt them.
We present \pipeline, a synthetic data pipeline that produces colonoscopy video with both realistic appearance and exact labels.
First, we simulate endoscope trajectories through colon segments of CT colonography scans to produce exact depth and camera labels.
Second, a video generation model conditioned on this depth produces clips with the appearance of real colonoscopy, but with only approximate geometry.
Then, we fit surface materials to the generated frames and re-render each clip on the segmented geometry, giving the training images realistic appearance and exact geometry and material labels.
We fine-tune the multi-view geometry model D\'ej\`a View on 25,000 \pipeline clips to obtain \ours, which predicts depth, camera poses, relative albedo, and specular highlights from endoscopic video.
\ours reduces depth error by 46\% relative to the strongest baseline on the \cvd phantom benchmark. On whole synthetic videos, \ours's camera trajectory error is 11.9\,mm, against 47.0\,mm for the next best model. We further evaluate geometry by inverse rendering of synthetic deforming scenes, where \ours's predictions recover tissue motion with an error of 1.2\,mm, against 3.2\,mm from \vggto's predictions. Physically based synthetic data thus offers a practical route to geometry foundation models in domains without real labels.
\end{abstract}
 
\section{Introduction}
\label{sec:intro}

Learning 3D geometry from video depends on ground-truth labels, which cannot be captured inside the human body during an endoscopic procedure.
In colonoscopy (the gold standard for colorectal cancer screening), the camera, the light, and the tissue all move.
The camera rotates quickly past a wet wall with little texture, the light moves with it and changes the shading and highlights of every view, and the tissue itself deforms.
These conditions break the assumptions that geometry models~\cite{wang2025vggt,vggtomega,dejaview} learn from everyday scenes.
Adapting these models to the colon requires labeled colonoscopy video, but real labels are limited to a few silicone phantoms~\cite{bobrow2023c3vd,golhar2026c3vdv2} and sparse pseudo-labels~\cite{azagra2023endomapper}.
Existing synthetic data~\cite{rau2024simcol3d}, in turn, offer exact labels or realistic appearance, but not both.

We resolve this trade-off with \pipeline, a synthetic data pipeline that uses generated video only as a reference for appearance, and re-renders each clip on known geometry so that its labels are exact. Our contributions are:
\vspace{0.5em} \begin{itemize}\setlength{\itemsep}{0.4em}
\item \textbf{Realistic synthetic colonoscopy video with exact labels.} In \pipeline, we simulate endoscope trajectories inside colons segmented from CT colonography scans, and condition a video generation model on the depth along each trajectory to produce a clip that looks like real colonoscopy but follows the geometry only approximately. We then fit a physically based material to the generated clip and re-render it on the segmented surface, which keeps its appearance and gives exact labels for depth, cameras, surface normals, albedo, and specular highlights (Sec.~\ref{sec:corpus}).
\item \textbf{Accurate colonoscopy geometry from synthetic supervision.} We fine-tune the multi-view geometry model D\'ej\`a View (\dv)~\cite{dejaview} on 25,000 \pipeline clips, with material heads and a track-consistency loss that the exact labels support, to obtain \ours. Against 13 generalist and endoscopy-specific models, \ours has the lowest depth error and camera trajectory error on most benchmarks, and ranks in the top three on all of them (Sec.~\ref{sec:results}). \item \textbf{Tissue-motion evaluation by inverse rendering.} Depth and pose metrics do not measure the motion of the tissue itself. We therefore initialize a per-scene inverse-rendering reconstruction from a model's depth and cameras, then score the tissue motion that the reconstruction recovers (Sec.~\ref{sec:trainer}).
\end{itemize}
\vspace{0.5em} 

On the \cvd phantom benchmark, \ours reduces the depth error (\absrel) from 0.0657 for the strongest baseline to 0.0358, and over whole synthetic videos its camera trajectory error is a quarter of that of \stv~\cite{xiao2025spatialtrackerv2} (11.9\,mm against 47.0\,mm). In the tissue-motion evaluation, a reconstruction initialized from \ours recovers motion with 2.8$\times$ lower error than one from \vggto.  \section{Related work}
\label{sec:related}

\paragraph{Geometry estimation.}
Feed-forward models predict scene geometry from images without per-scene optimization, and have grown from pairwise point-map regression~\cite{wang2024dust3r,leroy2024mast3r} to models that predict cameras, depth, and point maps for hundreds of views at once~\cite{wang2025spann3r,wang2025cut3r,yang2025fast3r,wang2025vggt,vggtomega,wang2025pi3,lin2025depthanything3}.
These models are trained on general-purpose scenes, whose surfaces, lighting, and motion differ from those of the colon.
We build on \dv~\cite{dejaview}, which refines an internal state by iterating a shared transformer block.

\begin{figure}[b]
\centering
\includegraphics[width=\columnwidth]{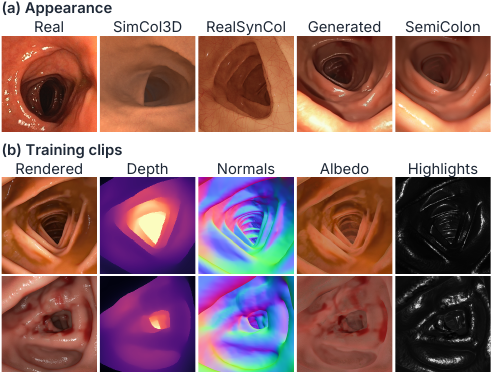} \caption{\textbf{\pipeline clips.} (a) Real colonoscopy, two existing synthetic datasets, a generated clip, and its \pipeline re-render. (b) Two \pipeline clips with their exact depth, normal, albedo, and highlight labels.}
\label{fig:clips}
\vspace{-3pt}\end{figure}

Geometry models built for endoscopy must instead learn from phantoms, simulators, or real video that lacks geometric labels.
Earlier models adapt self-supervised depth and ego-motion estimation~\cite{godard2019monodepth2,ozyoruk2021endoslam,shao2022afsfm} or fine-tune depth foundation models~\cite{yang2024depthanything,cui2024endodac}. More recent ones take video as input and estimate depth~\cite{hardy2025coloncrafter,endodav,endostreamdepth} or point maps and cameras~\cite{endo3r}, as does the concurrent SCOPE-4D~\cite{scope4d}.
Most of these models are limited by their supervision, since self-supervision never sees ground-truth geometry and the few datasets that have such ground truth are also the benchmarks.
In contrast, \ours trains only on \pipeline clips, whose labels are exact and independent of the benchmarks.

\paragraph{Synthetic training data.}
Synthetic data provide exact labels, but transfer to real images only as far as they resemble those images~\cite{tobin2017domain,gaidon2016virtualkitti,roberts2021hypersim,ke2024marigold,yang2024depthanythingv2}.
In endoscopy, depth networks trained on rendered colon images~\cite{mahmood2018deep} bridge the two domains with adversarial training or image translation~\cite{rau2019implicit,mathew2020xdcyclegan}, which does not preserve the geometry exactly.
DEFCOL~\cite{defcol} instead conditions a video generation model on rendered colon geometry, which gives realistic clips of deforming colons with time-resolved 3D ground truth. \pipeline builds on this idea and re-renders the generated video on the segmented colon surface, which keeps the labels exact and adds albedo and specular-highlight labels that existing colonoscopy datasets lack.

\paragraph{Inverse rendering.}
Predicted geometry can initialize inverse rendering, which fits a scene's shape, appearance, and motion to its video.
Reconstructions of deforming scenes take camera poses and depth from stereo endoscopes, external sensors, or a SLAM system~\cite{wang2022endonerf,liu2024endogaussian,yang2024deform3dgs,bonilla2024gaussianpancakes}; others lift depth and point tracks from pretrained models when only monocular video is available~\cite{localendogs,shapeofmotion,mosca}.
In both cases, the accuracy of the reconstruction depends on the geometry that initializes and supervises it.
We use this dependence to evaluate geometry models.
We reconstruct each clip as a single deforming triangle mesh~\cite{hardy2026gutsee,meshsplatting,milo} initialized from a model's depth and cameras, so that differences between reconstructions reflect the initialization.

 \section{Method}
\label{sec:method}

Our method has two parts (Fig.~\ref{fig:overview}).
First, \pipeline, our synthetic data pipeline, produces colonoscopy clips with realistic appearance and exact labels (Sec.~\ref{sec:corpus}).
Second, \dv~\cite{dejaview}, an existing multi-view geometry model, is fine-tuned on these clips (Sec.~\ref{sec:model}).
We then evaluate the resulting model by inverse rendering, measuring the tissue motion that a reconstruction initialized from its predictions recovers (Sec.~\ref{sec:trainer}).

\subsection{Synthetic data pipeline}
\label{sec:corpus}

\paragraph{Anatomy.}
The geometry of each clip is the colon surface of a patient, extracted from a CT colonography scan.
The colon is distended with gas during the scan, so segmenting the lumen yields the air--tissue interface as a mesh, together with a centerline. We segment scans of the ACRIN 6664 trial~\cite{johnson2008acrin,clark2013tcia} with TotalSegmentator~\cite{wasserthal2023totalsegmentator}. The training, validation, and test clips are drawn from disjoint sets of 607, 79, and 18 patients. 

\paragraph{Endoscope trajectories.}
We simulate endoscope trajectories that cover the camera motion of real procedures.
Each trajectory follows the centerline with one of six maneuvers, such as withdrawal, approach to the wall, or retroflexion, and carries the small rotations of a hand-held endoscope. The motion parameters are sampled from two distributions, one fitted to the motion statistics of real colonoscopy video and a broader one that also covers motion and fields of view beyond the real recordings. 

\paragraph{Appearance.}
Realistic appearance comes from a video generation model conditioned on rendered geometry, following DEFCOL~\cite{defcol}. We render the depth of the surface along each trajectory and use this depth to condition LTX-2.5~\cite{hacohen2026ltx2}.
We adapt LTX-2.5 to colonoscopy with an RGB adapter trained on 50,000 real endoscopy clips from a clinical archive and from EndoMapper~\cite{azagra2023endomapper}, and with a depth-conditioning LoRA trained on real video paired with ColonCrafter~\cite{hardy2025coloncrafter} disparity. The generated video has the appearance of real colonoscopy (Fig.~\ref{fig:clips}a), but the generated frames follow the conditioning depth only approximately, so the simulated labels no longer describe them exactly. 

\paragraph{Fit and render.}
To make the labels exact, we fit a physically based material to each generated video and render the clip again on the segmented surface.
The renderer follows the image formation of an endoscope, in which light guides beside the lens illuminate the tissue with a beam whose intensity falls off with the square of the distance. Tissue is modeled as a dielectric with a Cook--Torrance specular lobe~\cite{cooktorrance1982,walter2007ggx} over a diffuse term, and the renderer also accounts for subsurface scattering, interreflection, and the camera response. We fit the albedo and a specular weight on the surface mesh through the renderer, so that the rendered frames match the generated video. The rendered clip carries depth, camera, and surface-normal labels computed from the same mesh, and 5,000 clips also carry material labels, the albedo and a specular highlight map (Fig.~\ref{fig:clips}b). 

\paragraph{Deformation.}
One fifth of the clips contain tissue motion, which we produce by deforming the segmented surface with a smooth displacement field.
The field takes one of ten forms, such as a change of caliber, a ring contraction, or a traveling peristaltic wave, and two of the ten are the deformation generators of DEFCOL. The displacement field is constrained so that the surface does not fold onto itself.
Every point of the mesh can therefore be followed through the clip and keeps the fitted material. Each frame is rendered from the deformed surface, which gives exact depth, normal, and material labels, and the known displacement of each surface point gives the 3D tissue motion. Each deforming clip also has a rigid counterpart with the same anatomy, trajectory, and material.

\paragraph{Corpus composition.}
We compose the corpus to cover the conditions under which the model is evaluated.
We describe each clip by statistics of geometry and camera motion, and compare the distribution of these statistics with that of reference recordings from \cvd, EndoMapper, and DEFCOL.
Where a region of the reference distribution is under-represented, we generate additional clips to fill that region.
The final corpus has 25,000 clips, of which 5,000 are deforming, 5,000 are their rigid counterparts, and 15,000 are further rigid clips (details in the supplement).

\begin{figure*}[t]
\centering
\includegraphics[width=\linewidth]{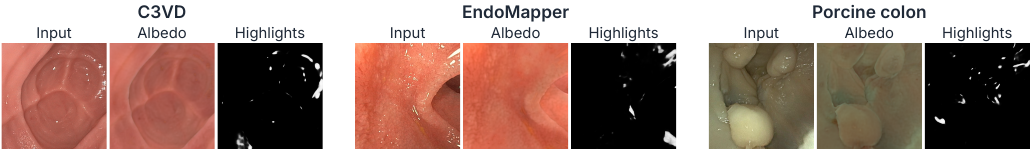} \caption{\textbf{Material predictions.} On real frames of \cvd, EndoMapper, and an ex vivo porcine colon, \ours predicts an albedo without the light's falloff or highlights, and a map of the highlights.} \label{fig:materials}
\end{figure*}

\subsection{Training}
\label{sec:model}

\paragraph{Base model.}
\ours is \dv fine-tuned on \pipeline clips, with heads added for materials.
Given a monocular endoscopy video, it predicts a depth map $D_t$ and a camera pose $T_t$ for each frame $I_t$, with one focal length and one scale per window, since monocular video does not fix metric size.
It also predicts a relative albedo $\tilde\rho_t$, determined up to a per-channel factor, and a highlight map $S_t$, the share of each pixel's luminance due to specular reflection.
\dv encodes each view into patch tokens and refines the tokens by applying one shared pair of frame-wise and global attention blocks repeatedly, so that the model gains capacity through iteration without adding parameters. From the refined tokens, \dv predicts a depth map and a ray map for each view, and we fit a camera to each ray map (Sec.~\ref{sec:protocol}). We choose \dv because the weight sharing makes the model compact, with about one tenth of the parameters of VGGT and \vggto, while its authors report a higher average accuracy than both across five reconstruction benchmarks. 

\paragraph{Material heads.}
Both material maps (Fig.~\ref{fig:materials}) come from an appearance decoder that has the architecture of the depth decoder and is initialized from it, followed by a residual U-Net that refines the decoded maps at full resolution from the input image.
Images determine albedo only up to a per-channel factor shared with exposure and white balance, so the target is the albedo divided by the median albedo of the tissue pixels in the input views.
The material loss $\mathcal{L}_{\mathrm{mat}}$ is a Laplace negative log-likelihood of the log relative albedo, plus a binary cross-entropy and a soft Dice loss on the highlight map.
The material loss is detached from the shared backbone, so the geometry predictions are unaffected by the material heads.

\begin{table*}[t]
\centering
\caption{\textbf{Depth and point maps.}
Rows: generalist multi-view, endoscopy and depth-only models. Depth is aligned by one median
scale per window (ColonCrafter by scale and shift in disparity). Acc.\ and Comp.\ are the mean
distances in mm from the predicted points to the true surface and from the true surface to the
predicted points.
\textsuperscript{\dag}Trained on benchmark data (Endo3R on \cvd and EndoMapper,
EndoStreamDepth on SimCol3D). Green shading marks the best three values of each column, darkest for the best.}
\label{tab:depth}
\scriptsize
\setlength{\tabcolsep}{0.3pt}
\setlength{\extrarowheight}{0.5pt}
\begin{tabular}{@{}p{60pt}*{17}{>{\centering\arraybackslash}p{\dimexpr(\textwidth-60pt-34\tabcolsep)/17\relax}}@{}}
\toprule
 & \multicolumn{5}{c}{Real rigid} & \multicolumn{6}{c}{Synthetic rigid} & \multicolumn{6}{c}{Synthetic deforming} \\
\cmidrule(lr){2-6}\cmidrule(lr){7-12}\cmidrule(lr){13-18}
 & \multicolumn{5}{c}{\textbf{\cvd}} & \multicolumn{3}{c}{\textbf{SemiColon}} & \multicolumn{3}{c}{\textbf{SimCol3D}} & \multicolumn{3}{c}{\textbf{EndoMapper}} & \multicolumn{3}{c}{\textbf{SemiColon}} \\
\cmidrule(lr){2-6}\cmidrule(lr){7-9}\cmidrule(lr){10-12}\cmidrule(lr){13-15}\cmidrule(lr){16-18}
\textbf{Method} & AbsRel\lowerbetter & $\delta_{1.25}$\higherbetter & Acc.\lowerbetter & Comp.\lowerbetter & F@1\higherbetter & AbsRel\lowerbetter & $\delta_{1.25}$\higherbetter & F@1\higherbetter & AbsRel\lowerbetter & $\delta_{1.25}$\higherbetter & F@1\higherbetter & AbsRel\lowerbetter & $\delta_{1.25}$\higherbetter & F@1\higherbetter & AbsRel\lowerbetter & $\delta_{1.25}$\higherbetter & F@1\higherbetter \\
\midrule
VGGT & 0.1894 & 0.6991 & 4.20 & 3.47 & 0.273 & 0.1654 & 0.7497 & 0.337 & 0.1943 & 0.7244 & 0.334 & 0.2080 & 0.6464 & 0.427 & 0.1852 & 0.6998 & 0.425 \\
\vggto & \cellcolor{rankthree}0.0696 & \cellcolor{ranktwo}0.9581 & \cellcolor{rankthree}2.04 & \cellcolor{ranktwo}1.46 & \cellcolor{rankthree}0.470 & 0.1397 & 0.7936 & \cellcolor{rankthree}0.376 & \cellcolor{rankthree}0.0375 & \cellcolor{rankthree}0.9970 & \cellcolor{ranktwo}0.780 & \cellcolor{ranktwo}0.0538 & \cellcolor{ranktwo}0.9945 & \cellcolor{ranktwo}0.628 & 0.1687 & 0.7356 & 0.440 \\
$\pi^3$ & 0.1096 & 0.8726 & 2.65 & 2.75 & 0.393 & \cellcolor{rankthree}0.1139 & 0.8658 & \cellcolor{ranktwo}0.404 & 0.1085 & 0.9080 & 0.446 & 0.0673 & 0.9877 & \cellcolor{rankthree}0.611 & 0.1335 & 0.8328 & \cellcolor{rankthree}0.483 \\
MapAnything & 0.2338 & 0.5940 & 4.66 & 7.82 & 0.177 & 0.2879 & 0.5028 & 0.174 & 0.1586 & 0.7549 & 0.346 & 0.0941 & 0.9253 & 0.542 & 0.2927 & 0.4968 & 0.253 \\
Depth Anything~3 & 0.1908 & 0.7049 & 3.96 & 5.83 & 0.314 & 0.1609 & 0.7485 & 0.345 & 0.0866 & 0.9509 & \cellcolor{rankthree}0.501 & \cellcolor{rankthree}0.0579 & \cellcolor{rankthree}0.9921 & 0.604 & 0.2063 & 0.6627 & 0.355 \\
\stv & 0.0963 & 0.9134 & 2.48 & 2.92 & 0.424 & 0.1415 & 0.7946 & 0.348 & 0.1201 & 0.8758 & 0.389 & 0.0904 & 0.9441 & 0.477 & 0.1705 & 0.7300 & 0.403 \\
\dv & \cellcolor{ranktwo}0.0657 & \cellcolor{rankthree}0.9369 & \cellcolor{ranktwo}1.55 & \cellcolor{rankthree}1.54 & \cellcolor{ranktwo}0.570 & 0.1942 & 0.6726 & 0.295 & 0.1145 & 0.8739 & 0.424 & 0.0781 & 0.9663 & 0.552 & 0.2340 & 0.6093 & 0.325 \\
\midrule
AF-SfMLearner & 0.3140 & 0.4821 & 5.70 & 7.37 & 0.174 & 0.3039 & 0.4798 & 0.202 & 0.3112 & 0.4444 & 0.233 & 0.2818 & 0.4652 & 0.272 & 0.3031 & 0.4828 & 0.301 \\
EndoDAC & 0.2311 & 0.6151 & 4.49 & 5.25 & 0.232 & 0.2198 & 0.6094 & 0.261 & 0.2333 & 0.5695 & 0.275 & 0.1585 & 0.7390 & 0.392 & 0.2272 & 0.5988 & 0.370 \\
EndoDAV & 0.2172 & 0.6410 & 4.69 & 5.26 & 0.213 & 0.2063 & 0.6448 & 0.256 & 0.2074 & 0.6201 & 0.261 & 0.1573 & 0.7401 & 0.352 & 0.2214 & 0.6189 & 0.371 \\
Endo3R\textsuperscript{\dag} & 0.1134 & 0.8719 & 2.66 & 1.59 & 0.397 & 0.1479 & 0.7837 & 0.342 & 0.1613 & 0.7549 & 0.347 & 0.1267 & 0.8406 & 0.453 & 0.1602 & 0.7630 & \cellcolor{ranktwo}0.488 \\
\midrule
ColonCrafter & 0.0985 & 0.9244 & -- & -- & -- & \cellcolor{ranktwo}0.1003 & \cellcolor{ranktwo}0.9154 & -- & 0.1040 & 0.9214 & -- & 0.0797 & 0.9609 & -- & \cellcolor{ranktwo}0.1188 & \cellcolor{ranktwo}0.8705 & -- \\
EndoStreamDepth\textsuperscript{\dag} & 0.1123 & 0.8754 & -- & -- & -- & 0.1151 & \cellcolor{rankthree}0.8757 & -- & \cellcolor{rankone}\textbf{0.0236} & \cellcolor{rankone}\textbf{0.9993} & -- & 0.0780 & 0.9610 & -- & \cellcolor{rankthree}0.1236 & \cellcolor{rankthree}0.8474 & -- \\
\midrule
\textbf{\ours} & \cellcolor{rankone}\textbf{0.0358} & \cellcolor{rankone}\textbf{0.9898} & \cellcolor{rankone}\textbf{0.90} & \cellcolor{rankone}\textbf{0.66} & \cellcolor{rankone}\textbf{0.740} & \cellcolor{rankone}\textbf{0.0169} & \cellcolor{rankone}\textbf{0.9992} & \cellcolor{rankone}\textbf{0.913} & \cellcolor{ranktwo}0.0242 & \cellcolor{ranktwo}0.9981 & \cellcolor{rankone}\textbf{0.896} & \cellcolor{rankone}\textbf{0.0408} & \cellcolor{rankone}\textbf{0.9952} & \cellcolor{rankone}\textbf{0.715} & \cellcolor{rankone}\textbf{0.0423} & \cellcolor{rankone}\textbf{0.9985} & \cellcolor{rankone}\textbf{0.848} \\
\bottomrule
\end{tabular}
\end{table*}
 \begin{table*}[t]
\centering
\caption{\textbf{Camera poses.}
ATE in mm, RPE rotation in degrees, AUC at $30^\circ$. On EndoMapper real, the reference poses
are from COLMAP and ATE is in scene depths. Still: false camera motion on still-camera videos, as
path length over scene depth. EndoDAV predicts almost no camera motion and is not ranked in this
column.
\textsuperscript{\dag}Trained on \cvd and EndoMapper.
Shading as in Table~\ref{tab:depth}.}
\label{tab:cameras}
\scriptsize
\setlength{\tabcolsep}{0.3pt}
\setlength{\extrarowheight}{0.5pt}
\begin{tabular}{@{}p{60pt}*{17}{>{\centering\arraybackslash}p{\dimexpr(\textwidth-60pt-34\tabcolsep)/17\relax}}@{}}
\toprule
 & \multicolumn{3}{c}{Real rigid} & \multicolumn{3}{c}{Real deforming} & \multicolumn{3}{c}{Real patients} & \multicolumn{4}{c}{Synthetic rigid} & \multicolumn{4}{c}{Synthetic deforming} \\
\cmidrule(lr){2-4}\cmidrule(lr){5-7}\cmidrule(lr){8-10}\cmidrule(lr){11-14}\cmidrule(lr){15-18}
 & \multicolumn{3}{c}{\textbf{\cvd}} & \multicolumn{3}{c}{\textbf{\cvd}} & \multicolumn{3}{c}{\textbf{EndoMapper}} & \multicolumn{2}{c}{\textbf{SemiColon}} & \multicolumn{2}{c}{\textbf{SimCol3D}} & \multicolumn{2}{c}{\textbf{EndoMapper}} & \multicolumn{2}{c}{\textbf{SemiColon}} \\
\cmidrule(lr){2-4}\cmidrule(lr){5-7}\cmidrule(lr){8-10}\cmidrule(lr){11-12}\cmidrule(lr){13-14}\cmidrule(lr){15-16}\cmidrule(lr){17-18}
\textbf{Method} & ATE\lowerbetter & RPE\lowerbetter & AUC\higherbetter & ATE\lowerbetter & AUC\higherbetter & Still\lowerbetter & ATE\lowerbetter & RPE\lowerbetter & AUC\higherbetter & ATE\lowerbetter & AUC\higherbetter & ATE\lowerbetter & AUC\higherbetter & ATE\lowerbetter & AUC\higherbetter & ATE\lowerbetter & AUC\higherbetter \\
\midrule
VGGT & 2.451 & 0.846 & 0.539 & 3.631 & 0.344 & 0.526 & 0.1323 & 1.877 & 0.269 & 1.601 & 0.411 & 1.276 & 0.452 & 2.836 & 0.570 & 1.863 & 0.319 \\
\vggto & \cellcolor{rankthree}0.899 & \cellcolor{ranktwo}0.335 & \cellcolor{rankthree}0.774 & \cellcolor{rankone}\textbf{1.375} & \cellcolor{rankthree}0.509 & 0.488 & \cellcolor{ranktwo}0.0392 & 1.115 & 0.520 & \cellcolor{ranktwo}0.501 & \cellcolor{rankthree}0.730 & \cellcolor{ranktwo}0.141 & \cellcolor{ranktwo}0.959 & 2.247 & \cellcolor{rankthree}0.631 & \cellcolor{rankthree}0.967 & \cellcolor{ranktwo}0.490 \\
$\pi^3$ & 1.147 & 0.532 & 0.674 & 1.969 & 0.482 & 0.512 & 0.0681 & 1.357 & 0.437 & 0.594 & 0.614 & 0.592 & 0.686 & 2.515 & 0.587 & 0.998 & 0.435 \\
MapAnything & 1.777 & 2.214 & 0.500 & 3.073 & 0.354 & 1.579 & 0.1113 & 2.453 & 0.308 & 2.460 & 0.261 & 1.383 & 0.433 & 2.374 & 0.561 & 2.530 & 0.229 \\
Depth Anything~3 & 1.142 & 0.698 & 0.707 & \cellcolor{rankthree}1.849 & 0.423 & 0.594 & \cellcolor{rankone}\textbf{0.0377} & \cellcolor{ranktwo}0.973 & \cellcolor{rankone}\textbf{0.560} & \cellcolor{rankthree}0.526 & \cellcolor{ranktwo}0.732 & \cellcolor{rankthree}0.371 & \cellcolor{rankthree}0.749 & \cellcolor{rankthree}2.167 & \cellcolor{ranktwo}0.636 & \cellcolor{ranktwo}0.889 & \cellcolor{rankthree}0.489 \\
\stv & 1.109 & 0.409 & 0.749 & 2.398 & 0.381 & 0.684 & 0.0453 & \cellcolor{rankthree}1.005 & 0.498 & 0.598 & 0.650 & 0.651 & 0.556 & 2.245 & 0.602 & 1.054 & 0.432 \\
\dv & \cellcolor{ranktwo}0.691 & 1.106 & \cellcolor{ranktwo}0.846 & 1.904 & 0.421 & 0.534 & 0.0503 & 1.021 & \cellcolor{rankthree}0.533 & 0.850 & 0.652 & 0.518 & 0.677 & \cellcolor{ranktwo}2.034 & 0.629 & 1.405 & 0.388 \\
\midrule
AF-SfMLearner & 1.721 & \cellcolor{rankthree}0.336 & 0.579 & 2.343 & \cellcolor{ranktwo}0.530 & \cellcolor{rankthree}0.279 & 0.0799 & 1.359 & 0.339 & 1.579 & 0.121 & 0.762 & 0.258 & 3.539 & 0.202 & 1.773 & 0.106 \\
EndoDAC & 1.940 & 0.340 & 0.552 & 2.685 & 0.430 & \cellcolor{rankone}\textbf{0.235} & 0.0842 & 1.393 & 0.326 & 1.812 & 0.105 & 0.842 & 0.276 & 3.835 & 0.211 & 1.936 & 0.085 \\
EndoDAV & 3.317 & 0.404 & 0.171 & 4.061 & 0.167 & 0.079 & 0.1277 & 1.508 & 0.151 & 1.769 & 0.054 & 1.238 & 0.000 & 4.671 & 0.042 & 1.805 & 0.059 \\
Endo3R\textsuperscript{\dag} & 4.781 & 2.175 & 0.245 & 5.120 & 0.334 & 1.166 & 0.1699 & 3.358 & 0.155 & 3.397 & 0.093 & 4.326 & 0.103 & 10.854 & 0.151 & 3.424 & 0.098 \\
\midrule
\textbf{\ours} & \cellcolor{rankone}\textbf{0.318} & \cellcolor{rankone}\textbf{0.174} & \cellcolor{rankone}\textbf{0.898} & \cellcolor{ranktwo}1.609 & \cellcolor{rankone}\textbf{0.552} & \cellcolor{ranktwo}0.267 & \cellcolor{rankthree}0.0408 & \cellcolor{rankone}\textbf{0.786} & \cellcolor{ranktwo}0.556 & \cellcolor{rankone}\textbf{0.052} & \cellcolor{rankone}\textbf{0.938} & \cellcolor{rankone}\textbf{0.088} & \cellcolor{rankone}\textbf{0.963} & \cellcolor{rankone}\textbf{1.985} & \cellcolor{rankone}\textbf{0.657} & \cellcolor{rankone}\textbf{0.468} & \cellcolor{rankone}\textbf{0.753} \\
\bottomrule
\end{tabular}
\end{table*}
 \paragraph{Training objective.}
\ours is trained with the losses of \dv and three additions that our labels support,
\begin{equation}
\mathcal{L} = \mathcal{L}_{\mathrm{DV}} + \lambda_{n}\,\mathcal{L}_{n} + \mathcal{L}_{\mathrm{track}} + \mathcal{L}_{\mathrm{mat}}.
\end{equation}
Here $\mathcal{L}_{\mathrm{DV}}$ collects the point-map, depth, depth-gradient, ray, and camera losses of \dv at their original weights.
The normal loss $\mathcal{L}_{n} = 1 - \hat{\mathbf{n}}\cdot\mathbf{n}$, averaged over pixels, penalizes the angle between the true surface normal $\mathbf{n}$ and the normal $\hat{\mathbf{n}}$ of the predicted depth, with $\lambda_{n}=0.1$.
The track-consistency loss $\mathcal{L}_{\mathrm{track}}$, taken from the released code of \vggto~\cite{vggtomega}, compares the predicted and true 3D offsets of each surface point between two frames in which the point is visible.
Because the corpus gives the position of every surface point in every frame, the track supervision is exact and, on deforming clips, includes tissue motion.

\paragraph{Schedule.}
We fine-tune in a single stage on the full corpus for 10,000 updates and use the final checkpoint.
Each training sample has 32 views at $504\times504$ pixels, drawn as consecutive, strided, or random frames of a clip (loss definitions, optimization settings, augmentations, and checkpoint selection in the supplement). 

\subsection{Tissue-motion evaluation}
\label{sec:trainer}

Depth error and camera error do not measure the motion of the tissue itself.
We therefore also evaluate predicted geometry by inverse rendering, in which we initialize a per-scene reconstruction from a model's depth and cameras, then measure the tissue motion that the reconstruction recovers (Sec.~\ref{sec:inv-results}).
The reconstruction is a single opaque triangle mesh, so that each pixel is explained by one surface point and tissue motion is the motion of the mesh vertices. The geometry of the mesh comes from the initialization. To build it, point tracks from AllTracker~\cite{alltracker}, used without fine-tuning, are lifted to 3D with the predicted depth and carry the depth maps of all views to a common rest state, where they are fused into one mesh. With geometry and motion held fixed, the surface material, the light, and a per-view exposure are then fitted so that the mesh, posed at each frame's time, reproduces that frame under the image-formation model of \pipeline (Sec.~\ref{sec:corpus}).
Because the surface is opaque, the reconstruction cannot absorb an error in the initial geometry by blending semi-transparent primitives along a ray, as Gaussian and volumetric representations can.
The motion that the reconstruction recovers therefore reflects the quality of the initialization.
 \section{Experiments}
\label{sec:experiments}
\subsection{Datasets}
\label{sec:datasets}

We evaluate on real and synthetic colonoscopy data only, grouped as in Tables~\ref{tab:depth} and~\ref{tab:cameras}.

\paragraph{Real.}
\cvd~\cite{bobrow2023c3vd,golhar2026c3vdv2} consists of videos of silicone colon phantoms recorded with a robot-held colonoscope, with depth and camera poses registered to each phantom's 3D model.
We use three parts of \cvd.
The first is 22 registered rigid sequences, 12 from the first release and 10 from the second, which form our main benchmark for depth and cameras. The second is the 15 deformation videos of the second release, 9 with a moving camera and 6 with a still one, which have reference poses but no depth. The third is the 12 screening videos of both releases, each a full pass through one phantom, on which we evaluate whole-video trajectories.
EndoMapper~\cite{azagra2023endomapper} provides real colonoscopy of two patients, with camera poses from COLMAP reconstructions as the reference.
We also recorded two screening videos of an ex vivo porcine colon with a calibrated clinical colonoscope. The porcine videos have no ground truth and are used for qualitative results, and we will release them with the calibration. 

\paragraph{Synthetic.}
The \pipeline test set has 100 rigid and 100 deforming clips, rendered from 18 patients that appear in no training or validation clip. SimCol3D~\cite{rau2024simcol3d}, the six simulated sequences of EndoMapper, and RealSynCol~\cite{realsyncol} are rendered from colon meshes by other groups.
On RealSynCol we evaluate whole-video trajectories on the three colons whose patients are not among our training patients. Results on DEFCOL are given in the supplement.

\begin{figure*}[t]
\centering
\includegraphics[width=\textwidth]{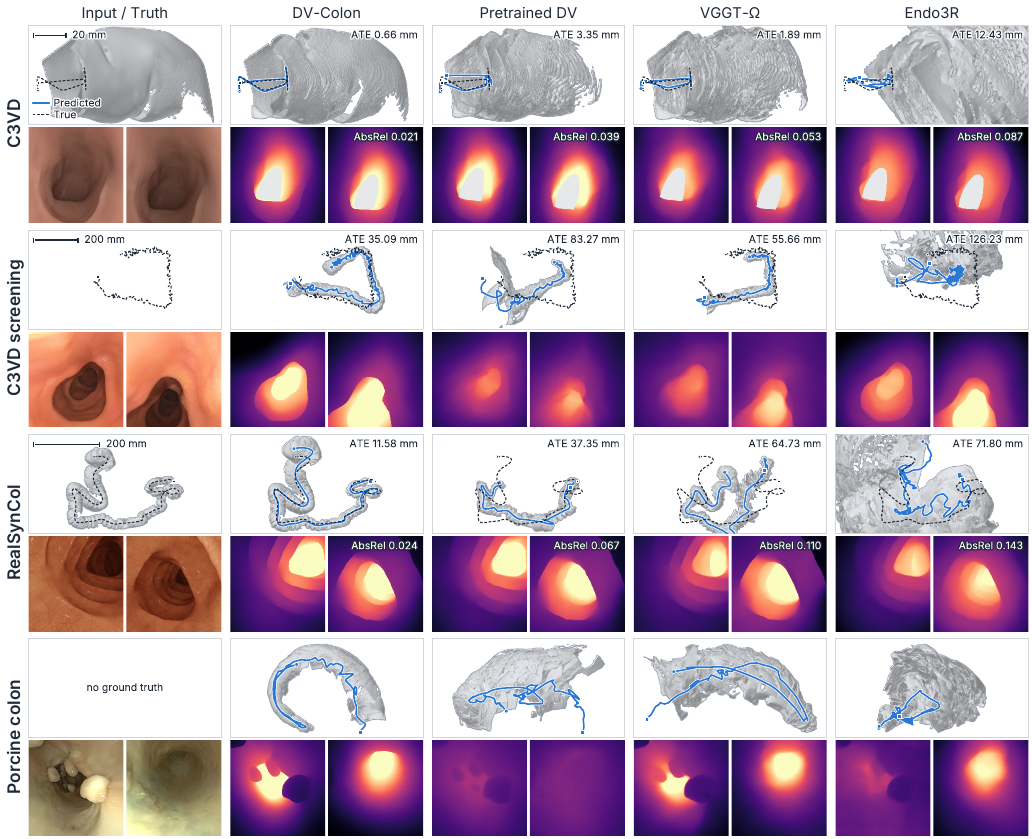} \caption{\textbf{Qualitative results.}
Top: the surface meshed from each model's depth and cameras chained over the whole video, with the predicted camera path (blue) and the true path (dashed); the first column shows the true surface. Bottom: two input views of one 32-view window and each model's depth for them (dark is near; blank pixels have no ground-truth depth). ATE and AbsRel are those of the video and window shown. For the \cvd screening video, the only ground truth is the camera path, and the porcine colon has no ground truth.}
\label{fig:qual-geometry}
\end{figure*}

\subsection{Evaluation protocol}
\label{sec:protocol}

\paragraph{Windows.}
Every model is evaluated on the same windows of 32 consecutive views, which tile each sequence without overlap.
Because the datasets are recorded at different speeds, we sample each dataset at a fixed frame stride, the same for every model, so that the camera motion between views is in a comparable range across datasets. 

\paragraph{Cameras.}
Camera metrics are computed from each model's own cameras.
For \ours and \dv, which predict a ray map for each view, we fit one focal length per window (since one endoscope records the whole window) and solve the pose of each view under this focal length.

\paragraph{Metrics.}
Depth is evaluated by the absolute relative error (\absrel) and by the share of pixels within a factor of 1.25 of the true depth (\dthr), after aligning each window's prediction with one median scale.
For reconstruction, each model's depth is unprojected with the true intrinsics and placed with the model's own cameras, so that the score reflects depth and cameras together.
We report the F-score at 1\,mm (\fone), together with the accuracy and the completeness.
Cameras are aligned to the ground truth by one similarity transform per window~\cite{umeyama1991}, and we report the RMSE of the camera centers (ATE, the camera trajectory error), the rotation error between consecutive views (RPE), and the area under the pose accuracy curve up to $30^\circ$ (AUC@30).
On deformation videos with a still camera, any predicted camera motion is false, and we report the extent of this motion.
For each scene, we take the median of a metric over its windows, and we report the mean of these medians over scenes.
Whole-video metrics are averaged over videos. 

\begin{figure*}[t]
\centering
\includegraphics[width=\linewidth]{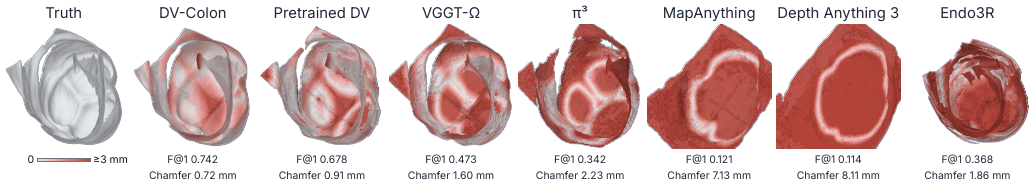} \caption{\textbf{Reconstructed surfaces.} One \cvd window reconstructed from each model's depth and cameras, colored by distance to the true surface, with its \fone and Chamfer distance.} \label{fig:recon-strip}
\end{figure*}
\paragraph{Baselines.}
\label{sec:baselines}
We compare with seven generalist multi-view models~\cite{dejaview,wang2025vggt,vggtomega,wang2025pi3,lin2025depthanything3,keetha2026mapanything,xiao2025spatialtrackerv2} and six endoscopy-specific models~\cite{endo3r,endodav,cui2024endodac,shao2022afsfm,endostreamdepth,hardy2025coloncrafter}, each run with its released code and weights (settings in the supplement).
Endo3R trains on \cvd and EndoMapper, and ColonCrafter is aligned by scale and shift in disparity. 

\paragraph{Tissue-motion evaluation.}
\label{sec:inv-protocol}
We reconstruct each scene (Sec.~\ref{sec:trainer}) from the depth and cameras of \ours, pretrained \dv, \vggto, and COLMAP~\cite{schoenberger2016sfm,schoenberger2016mvs}.
Each initialization is brought to metric scale with one ground-truth scale per window. The reconstructions share the point tracks, the intrinsics, a constant initial appearance, the optimizer settings, and the number of steps, so that they differ only in the initialization.
The test data are 89 windows of 42 scenes from \cvd, RealSynCol, and 40 deforming clips of the \pipeline test set.
On the deforming clips, whose true tissue motion is known, we report the error of the recovered motion. Every eighth view is also held out of the fit, and on the held-out views we report PSNR and depth error.

 \section{Results}
\label{sec:results}

\subsection{Depth and point maps}
\label{sec:res-depth}
\label{sec:res-summary}
\label{sec:res-c3vd}

\ours has the lowest depth error on every benchmark except SimCol3D, where it is second to EndoStreamDepth, a model trained on that dataset (Table~\ref{tab:depth}, with depth maps in Fig.~\ref{fig:qual-geometry}).
On the real \cvd phantom, it reduces \absrel from 0.0657 for the strongest baseline, pretrained \dv, to 0.0358. The margin is wider on the \pipeline test set, which shares the image formation of the training clips.
The reconstructed points show the same pattern (Fig.~\ref{fig:recon-strip}). \ours has the highest \fone on all five benchmarks, and on \cvd its accuracy and completeness are 0.90 and 0.66\,mm, against 1.55 and 1.46\,mm for the best baseline on each measure.
Fine-tuning improves on pretrained \dv in every column of the table. 

\subsection{Camera poses}
\label{sec:res-cameras}
\label{sec:res-beyond}
\begin{table}[t]
\centering
\caption{\textbf{Tissue-motion evaluation.} Held-out PSNR (dB), depth error (mm), and tissue-motion error (mm) of the reconstruction from each initialization. GT: true depth, cameras, and tracks.} \label{tab:inv}
\scriptsize
\setlength{\tabcolsep}{0pt}
\setlength{\extrarowheight}{0.5pt}
\begin{tabular*}{\columnwidth}{@{\extracolsep{\fill}}lccccccc@{}}
\toprule
& \multicolumn{2}{c}{\textbf{\cvd}} & \multicolumn{3}{c}{\textbf{Deforming clips}} & \multicolumn{2}{c}{\textbf{RealSynCol}} \\
\cmidrule{2-3}\cmidrule{4-6}\cmidrule{7-8}
\textbf{Method} & PSNR\higherbetter & Depth\lowerbetter & PSNR\higherbetter & Depth\lowerbetter & Motion\lowerbetter & PSNR\higherbetter & Depth\lowerbetter \\
\midrule
\dv & 27.59 & 4.71 & 25.76 & 9.27 & 4.22 & 27.35 & 4.09 \\ \vggto & 27.70 & 4.70 & 26.72 & 6.62 & 3.25 & 25.52 & 5.92 \\ \midrule
\textbf{\ours} & \textbf{28.49} & \textbf{2.16} & \textbf{29.05} & \textbf{2.02} & \textbf{1.18} & \textbf{30.35} & \textbf{1.65} \\ \textcolor{gray}{GT} & \textcolor{gray}{29.22} & \textcolor{gray}{--} & \textcolor{gray}{32.04} & \textcolor{gray}{--} & \textcolor{gray}{--} & \textcolor{gray}{34.23} & \textcolor{gray}{--} \\ \bottomrule
\end{tabular*}
\end{table}

\ours is among the three best models in every column of Table~\ref{tab:cameras} and the best in most.
On the real \cvd phantom videos, its ATE is less than half that of the next model, pretrained \dv (0.318 against 0.691\,mm).
It stays close to the best on real videos of moving tissue, with the highest pose AUC on the deforming \cvd videos and the lowest rotation error on EndoMapper's real colonoscopy.
It is also the most accurate on the synthetic benchmarks, including SimCol3D and EndoMapper's simulated sequences, which are rendered by other groups. 

\label{sec:longtraj}
When predictions are chained over a whole video, errors accumulate where windows are joined (supplement). On the RealSynCol videos, \ours keeps its lead, with an ATE of 11.9\,mm against 47.0\,mm for \stv, the next model, and a drift of 13\% of the path length against 47\%. On the 12 real \cvd screening videos, \ours has the lowest ATE within single windows on every video. Over whole videos, however, its ATE of 72.5\,mm is comparable to the 75.5\,mm of \vggto. 

\subsection{Tissue motion}
\label{sec:inv-results}
\label{sec:rendering}
\begin{figure}[t]
\centering
\includegraphics[width=\columnwidth]{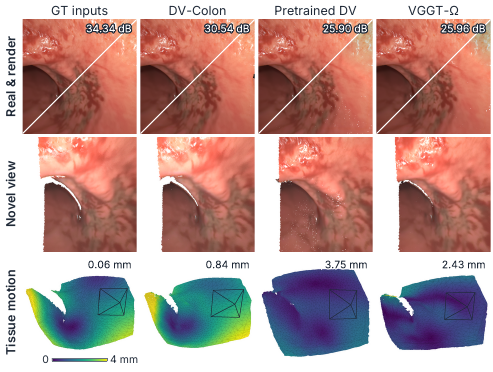} \caption{\textbf{Inverse rendering.} One deforming clip reconstructed from each initialization. Top: a held-out frame (real upper left, render lower right) with its PSNR. Middle: a novel view. Bottom: the tissue motion recovered between two frames, with the clip's tissue-motion error. GT: true depth, cameras, and tracks.} \label{fig:inv}
\end{figure}

On the 40 deforming clips, the reconstruction initialized from \ours recovers the 3D tissue motion with an error of 1.18\,mm, against 3.25\,mm from \vggto and 4.22\,mm from pretrained \dv (Table~\ref{tab:inv} and Fig.~\ref{fig:inv}).
A prediction of no motion has an error of 1.76\,mm on the same points, and \ours is the only initialization that improves on it. All three reconstructions use the same tracks, so the difference in motion error comes from the predicted depth and cameras.
On rigid scenes, where the tissue is still, the reconstruction from \ours keeps 99\% of the surface within 1.69\,mm of rest, against 5.35\,mm from \vggto. 

The reconstruction from \ours has higher held-out image quality and lower depth error than those from \vggto and pretrained \dv on every dataset.
Over the 42 scenes, its PSNR is 28.85\,dB and its depth error 2.07\,mm, against 27.15\,dB and 5.57\,mm from \vggto and 26.84\,dB and 6.51\,mm from pretrained \dv, so the stronger initialization is due to fine-tuning. COLMAP yields dense depth on only 14 of the 42 scenes, all rigid.
On these scenes, the reconstruction from \ours reaches 28.41\,dB, against 20.95\,dB from COLMAP. 

Given ground-truth depth, cameras, and tracks, the same method reaches 32.04\,dB on the deforming clips and 34.23\,dB on RealSynCol, which bounds what better inputs could add.
Starting from \vggto, \ours covers about half of the distance to this bound. 

\subsection{Materials}
\label{sec:materials}

The predicted albedo is largely free of the illumination falloff that dominates colonoscopy images (Fig.~\ref{fig:materials}). On real \cvd frames, the log luminance of the image falls with log distance to the surface at a slope of $-1.58$, close to the inverse-square value of $-2$, whereas the predicted albedo has a slope of $-0.22$. On the \pipeline test set, the highlight map separates highlights from other pixels with an AUROC of 0.984, against 0.655 for image luminance. 

\subsection{Ablations}
\label{sec:res-corpus}
\begin{table}[t]
\centering
\caption{\textbf{Ablations.} \dv fine-tuned for 10,000 updates on variants of the \pipeline corpus. ATE in mm.}
\label{tab:ablation-summary}
\scriptsize
\setlength{\tabcolsep}{0pt}
\setlength{\extrarowheight}{0.5pt}
\begin{tabular*}{\columnwidth}{@{\extracolsep{\fill}}lccccc@{}}
\toprule
 & \multicolumn{2}{c}{Real rigid} & \multicolumn{1}{c}{Real deforming} & \multicolumn{2}{c}{Synthetic deforming} \\
\cmidrule(lr){2-3}\cmidrule(lr){4-4}\cmidrule(lr){5-6}
 & \multicolumn{2}{c}{\textbf{\cvd}} & \multicolumn{1}{c}{\textbf{\cvd}} & \multicolumn{2}{c}{\textbf{SemiColon}} \\
\cmidrule(lr){2-3}\cmidrule(lr){4-4}\cmidrule(lr){5-6}
\textbf{Training data} & AbsRel\lowerbetter & ATE\lowerbetter & ATE\lowerbetter & AbsRel\lowerbetter & ATE\lowerbetter \\
\midrule
None (pretrained \dv) & 0.0657 & 0.691 & 1.904 & 0.2340 & 1.405 \\
Generated frames & 0.0524 & 0.545 & 2.033 & 0.0607 & 0.634 \\
Rigid clips only & \textbf{0.0337} & \textbf{0.295} & 1.745 & 0.0791 & 0.735 \\
Full corpus (\ours) & 0.0358 & 0.318 & \textbf{1.609} & \textbf{0.0423} & \textbf{0.468} \\
\bottomrule
\end{tabular*}
\end{table}
 
We ablate the two choices behind the corpus (Table~\ref{tab:ablation-summary}) and the choice of backbone.
First, training on the generated frames themselves in place of their re-rendered counterparts raises the \cvd \absrel from 0.0358 to 0.0524, so re-rendering accounts for more than half of the improvement over pretrained \dv, and the ATE is higher in every column. Second, replacing the deforming clips with their rigid counterparts makes the model slightly more accurate on rigid scenes but less accurate when the tissue moves, with the ATE on the deforming \pipeline test clips rising from 0.468 to 0.735\,mm. Finally, fine-tuning \vggto on the same corpus and schedule gives comparable accuracy (supplement), so \pipeline also applies to a second backbone, and \ours reaches this accuracy with one ninth of the parameters.  \section{Limitations}
\label{sec:limitations}

Our work has four main limitations. First, \pipeline's clips are only as realistic as its renderer and the video generation model. The generated video occasionally contains implausible frames, and a gap to real appearance remains.
When we re-render four real \cvd windows with \pipeline, the AbsRel of \ours falls from 0.0323 to 0.0216, which shows that \ours is more accurate on images that look like \pipeline clips. Second, \pipeline deforms the colon with prescribed displacement fields, which reproduce common motion patterns but are not a biomechanical simulation.
Third, like \dv, \ours does not explicitly represent deformation. Moving tissue can bias \ours's cameras, and the model does not predict tissue motion, which a separate reconstruction recovers from point tracks. Finally, \ours reconstructs windows of 32 views, and whole videos chained from these windows accumulate drift.  
\section{Conclusion}
\label{sec:conclusion}

We present \pipeline, a synthetic data pipeline for colonoscopy, and \ours, the geometry foundation model trained on its clips.
\ours leads 13 generalist and endoscopy-specific models in depth and camera pose estimation on most benchmarks and ranks in the top three on all of them, and in our tissue-motion evaluation its predictions recover the motion of deforming tissue.
Our approach departs from existing endoscopy models in its supervision, which comes from generated video re-rendered on colon surfaces segmented from CT, with realistic appearance and exact labels.
Since this supervision requires no ground truth from real video, the approach extends to other endoscopic procedures where it cannot be measured.

\pagebreak
\section*{Use of AI tools}
We used LLM-based coding agents, Claude Code (Anthropic) and Codex (OpenAI), throughout this work.
The agents helped plan experiments, write and refactor code, run and monitor experiments, compute and check the reported numbers, generate tables and figures from stored results, and draft and edit the text of the paper and supplement.
A vision-language model, Qwen3.8-27B, was one of the detectors used to screen generated clips for visual defects when the training corpus was built.
All experiments were approved by the authors, who reviewed the code, verified the results, and take full responsibility for the content of the paper.
The video generation model used in our data pipeline is part of the method and is described in Sec.~\ref{sec:method}.

{\small
\bibliographystyle{ieeenat_fullname}
\bibliography{refs}
}

\clearpage
\setcounter{section}{0}\setcounter{table}{0}\setcounter{figure}{0}\setcounter{equation}{0}
\renewcommand{\thesection}{S\arabic{section}}
\renewcommand{\thetable}{S\arabic{table}}
\renewcommand{\thefigure}{S\arabic{figure}}
\renewcommand{\theequation}{S\arabic{equation}}
\makeatletter
\renewcommand{\theHsection}{S\arabic{section}}
\renewcommand{\theHtable}{S\arabic{table}}
\renewcommand{\theHfigure}{S\arabic{figure}}
\renewcommand{\theHequation}{S\arabic{equation}}
\makeatother
\maketitlesupplementary

\noindent\textbf{Contents.}
Sec.~\ref{sec:supp-impl} gives the implementation details of \pipeline and of the training of \ours.
Sec.~\ref{sec:supp-pbr} describes the material fit and the renderer.
Sec.~\ref{sec:supp-coverage} gives the composition of the corpus.
Sec.~\ref{sec:supp-datasets} describes the datasets, the evaluation protocol, and the baselines.
Sec.~\ref{sec:supp-results} gives the results on each benchmark, and Sec.~\ref{sec:supp-longtraj} the results on whole videos.
Sec.~\ref{sec:supp-res-ablations} gives the ablations, and Sec.~\ref{sec:supp-runtime} the inference cost.
Sec.~\ref{sec:supp-inv} describes the tissue-motion evaluation.
Sec.~\ref{sec:supp-materials} evaluates the material predictions.
Sec.~\ref{sec:supp-limitations} measures the realism of the corpus and the accuracy that \ours loses on real frames.

\section{Implementation details}
\label{sec:supp-impl}

\begin{figure*}[t]
\centering
\includegraphics[width=\textwidth]{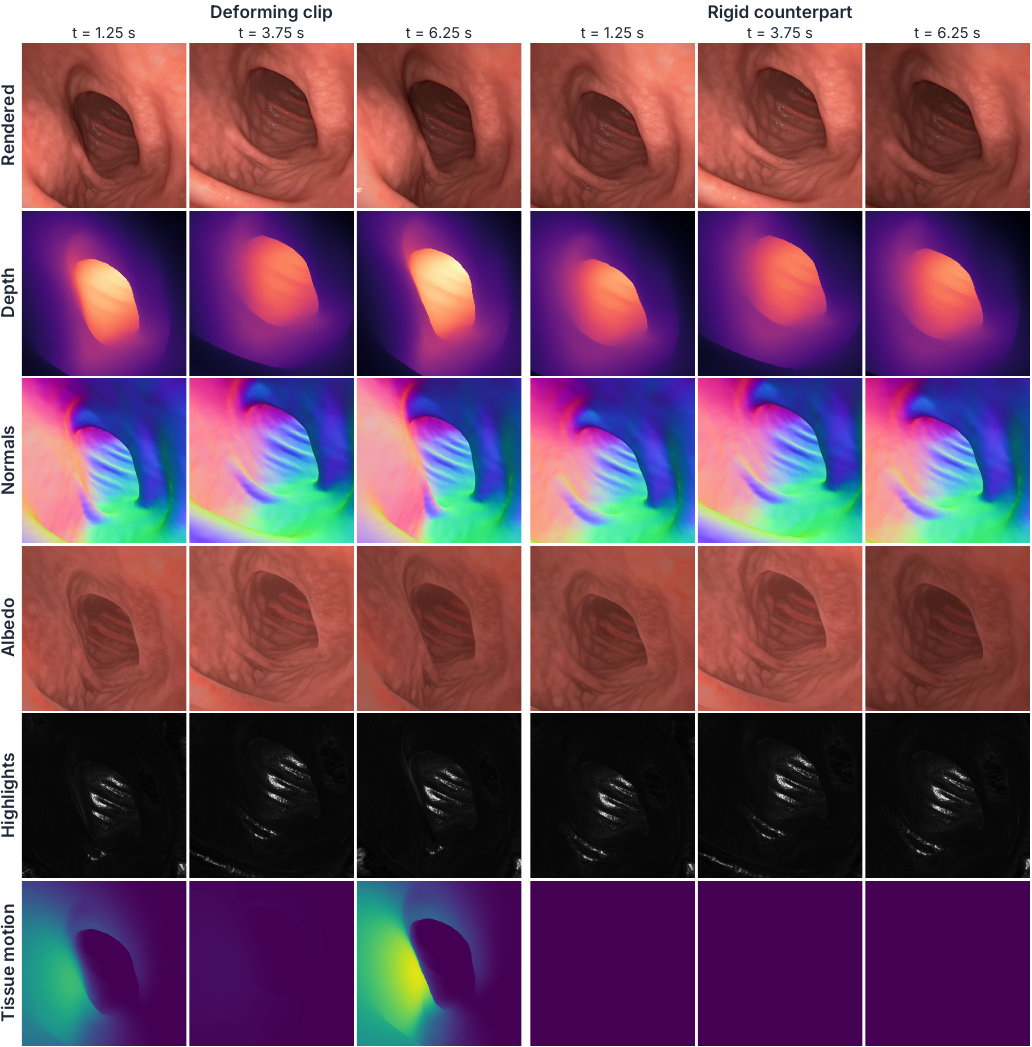} \caption{\textbf{A training clip and its labels.}
A deforming training clip, in which the wall is indented, and its rigid counterpart, at three frames each. The rows show the rendered frame, the depth, the surface normals, the albedo scaled to the frame's median color, the highlight label (the share of each pixel's luminance due to specular reflection), and the tissue motion since the first frame, which is zero in the rigid counterpart. Depth runs from 0.4 (dark) to 2.8 (bright) times the frame's median depth, the highlight label from 0 (black) to 1 (white), and tissue motion from 0 (purple) to 15\,mm (yellow).}
\label{fig:supp-corpus}
\end{figure*}

A \emph{scene} is a colon surface from CT with a camera trajectory and, if it deforms, a deformation.
The video generation model turns a scene into a \emph{generated video}, and the material fit and render turn that video into a \emph{training clip}, the final rendered clip with its labels.
Figure~\ref{fig:supp-corpus} shows a deforming training clip, its rigid counterpart (its surface and trajectory without the deformation), and their labels.
The paragraphs below follow a scene through \pipeline in the order the data flows, from its anatomy, trajectory, and deformation to the generated video, its screening, the material fit, and the training clip.
They then give the training of \ours, its material and track-consistency losses, and its augmentations.

\paragraph{Anatomy.}
We resample each CT series (one scan volume) to a grid with a spacing of at most 0.8\,mm, smooth it with a Gaussian of $\sigma=0.65$\,mm, and extract the surface of the segmented colon at the air--tissue boundary of $-800$ Hounsfield units. The centerline is the skeleton of the lumen enclosed by this surface. The training clips are drawn from 994 CT series of 607 patients, the validation clips from 105 series of 79 patients, and the test clips (Sec.~\ref{sec:supp-datasets}) from 18 further patients. 

\paragraph{Trajectories.}
Each trajectory performs one of six maneuvers along the centerline (withdrawal, advance, approach to the wall, hover, wall-following, and retroflexion). The maneuver is then perturbed in rotation and in position. In rotation, small random rotations shake the viewing direction and the roll angle, and a slower sweep turns the view away from the direction of travel and back. In position, the camera is displaced from the centerline towards the wall, with the view turned partly towards the wall, and it wobbles by small, smooth displacements. A trajectory is rejected if its view leaves the lumen or if the endoscope's shaft would intersect the wall.

The settings of a scene come from one of two sources. For 9,710 training clips, the settings are sampled from one of two distributions, one fitted to the rotation, roll, parallax, and dwell statistics of real colonoscopy video and one broader. For the other 15,290 training clips, a corpus planner (Sec.~\ref{sec:supp-coverage}) chooses the settings so that the corpus covers the statistics of reference recordings. The planned scenes add faster rotation and roll, close views of the wall, still cameras, collapsed lumens, fields of view from $50^\circ$ to $120^\circ$, and straight paths between two centerline points. 

\paragraph{Deformation.}
In each of the 5,000 deforming scenes, one of ten deformation forms displaces the surface within a local region, \begin{equation}
x_t = x + w(x)\,u_\phi(x,t),
\end{equation}
where $x$ is a point of the undeformed surface, $x_t$ its position at time $t$, $w$ a smooth weight that vanishes at the boundary of the region, and $u_\phi$ the form's displacement field with parameters $\phi$.
Table~\ref{tab:modes} lists the ten forms, eight of our own and the two published generators of DEFCOL~\cite{defcol}. The parameters of each form are bounded so that the deformed surface does not fold onto itself, and a check of the deformed mesh rejects scenes with flipped or collapsed faces. The strengths of the deformations are set so that the visible tissue motion covers the range of tissue motion in DEFCOL and extends beyond it. 

\begin{table}[t]
\centering
\caption{\textbf{Deformation forms.} The displacement of each form and the number of deforming scenes that use it.} \label{tab:modes}
\scriptsize
\setlength{\tabcolsep}{4pt}
\begin{tabular}{@{}llr@{}}
\toprule
Form & Displacement & Scenes \\
\midrule
Caliber change & uniform contraction (constant in 525 scenes) & 772 \\ Segmental contraction & Gaussian ring pinching and relaxing in place & 590 \\ Distension & the same ring, widening the lumen & 532 \\ Peristalsis & Gaussian contraction wave across the region & 503 \\ Bend & sideways sway of the local centerline & 440 \\ Bulk displacement & smooth, almost rigid motion of visible tissue & 282 \\ Slide & wall patch moved around the lumen & 155 \\ Indentation & wall patch pushed toward the axis & 147 \\ \midrule
DEFCOL peristalsis & Gaussian contraction waves along the lumen & 1,567 \\ DEFCOL centerline warp & segment cross-sections shifted across the axis & 12 \\ \bottomrule
\end{tabular}
\end{table}

\paragraph{Video generation.}
For each scene, we render the depth along the trajectory as a disparity video. The video generation model is conditioned on this video and on the prompt ``real gastrointestinal endoscopy video'', and it samples a 121-frame generated video with 25 denoising steps. 

\paragraph{Screening.}
A quality gate rejects generated videos with black, blown-out, or blurred frames, with repeated frames while the planned camera moves, with tissue color outside the 1st to 99th percentiles of clinical video, or with an excess of gray tissue or of small white specks. A defect screen then scores each generated video for six defect classes (surgical instruments, fluid, cuts or morphing, color casts, stripes, and a gray wash) with the vision-language model Qwen3.8-27B~\cite{qwen2026qwen38} and with SigLIP~2~\cite{tschannen2025siglip2}, and it computes four video-quality measures of the video. The screen flags a video according to a rule on these scores and measures, which we set on a development set of generated videos. A generated video that fails the gate or the screen is replaced by a regeneration with a new seed or by another screened generated video. 

\paragraph{Material fit and render.}
We fit a material to each screened generated video and render the training clip from the fitted material (Sec.~\ref{sec:supp-pbr}).
A deforming scene and its rigid counterpart share one material, fitted to the deforming scene's generated video. We accept a fit when its PSNR against the generated video is at least 18\,dB on pixels withheld from the fit. A rendered clip can show surface that the generated video does not, as a rigid counterpart can. Such surface takes its albedo from the neighboring surface, and we reject a fit when more than 2\% of the tissue pixels of the rendered clip lie on it. When a fit is rejected, the generated video is replaced.

\paragraph{Training clip.}
Each training clip has 121 frames at 16 or 8\,fps, rendered at $512\times512$ pixels, and training uses the $504\times504$ center crop. Every frame carries depth, camera, and surface-normal labels, and each training clip also carries point tracks, computed from depth and cameras in rigid clips and from the surface displacement in deforming clips. The material labels are the albedo and the highlight label (the share of each pixel's luminance due to specular reflection), and they are computed at every fourth frame of 5,000 training clips (4,000 rigid and 1,000 deforming). 

\paragraph{Model and training.}
We initialize from the public pretrained weights of \dv. The 32 views of a training sample are consecutive frames with probability 0.5, frames at a stride of 2 or 3 with probability 0.2, and random frames with probability 0.3. Training uses AdamW~\cite{loshchilov2019adamw} at a batch size of 16, with a learning rate of $2\times10^{-5}$, a weight decay of 0.05, and gradient clipping at 1.0. The learning rate warms up over 250 updates and then decays on a cosine schedule to one tenth of its peak, and it is multiplied by 0.1 for the patch embedding and by 10 for the material heads. We train in bfloat16 precision on 16 H100 GPUs for 10,000 updates and use the final checkpoint. At inference, we use the released value of 12 refinement iterations for every result. 

\paragraph{Material loss.}
The material labels of a pixel $p$ are the fitted diffuse albedo $\rho_p$ and the highlight label $s_p\in[0,1]$, the share of the pixel's luminance due to specular reflection. The albedo target is the relative albedo $\tilde\rho$, whose channel $c$ is $\tilde\rho_c=\rho_c/\mathrm{median}(\rho_c)$, with the median taken over the labeled tissue pixels of the input views. At each pixel, the material heads predict a relative albedo $\hat\rho_p$, the log scale $b_p$ of a Laplace distribution, and a highlight value $\hat s_p$. The material loss is $\mathcal{L}_{\mathrm{mat}}=\mathcal{L}_{\rho}+\mathcal{L}_{s}$, with \begin{align}
\mathcal{L}_{\rho} &= \frac{1}{\lvert\mathcal{M}\rvert}\sum_{p\in\mathcal{M}}\bigl(\epsilon_p\,e^{-b_p} + b_p\bigr), \\
\mathcal{L}_{s} &= \frac{1}{\lvert\mathcal{M}\rvert}\sum_{p\in\mathcal{M}}\mathrm{BCE}(\hat s_p, s_p) + \mathcal{L}_{\mathrm{Dice}}, \\
\mathcal{L}_{\mathrm{Dice}} &= 1-\frac{2\sum_{p}\hat s_p s_p+1}{\sum_{p}\hat s_p+\sum_{p}s_p+1},
\end{align}
where $\mathcal{M}$ is the set of tissue pixels with material labels, $\epsilon_p=\tfrac{1}{3}\lVert\log\hat\rho_p-\log\tilde\rho_p\rVert_1$ is the mean absolute error of the log albedo over the three color channels, and BCE is the binary cross-entropy. The Dice loss is computed over the pixels of $\mathcal{M}$ in each training clip and averaged over the clips of a batch. 

\paragraph{Track-consistency loss.}
We take the track-consistency loss from the released training code of \vggto~\cite{vggtomega} and give it a weight of 1. In each training sample, the loss uses point tracks of 512 surface points, drawn anew for each sample among the pixels of the first view; a track gives the position of its point in the first view and in every other view where the point is visible. For point $i$, the loss compares the predicted and true offsets of its 3D position between the first view and view $t$,
\begin{equation}
\mathcal{L}_{\mathrm{track}} = \frac{1}{3\lvert\mathcal{V}\rvert}\sum_{(i,t)\in\mathcal{V}} \Bigl\lVert\frac{\hat P_{i,0}-\hat P_{i,t}}{\hat r}-\frac{P_{i,0}-P_{i,t}}{r}\Bigr\rVert_1,
\end{equation}
where $P_{i,t}$ is the true position of point $i$ in view $t$, in the coordinates of the first camera, and $\hat P_{i,t}$ is the predicted point map of view $t$ at the pixel where the point appears. The scales $r$ and $\hat r$ are the mean distances from the origin of the true and predicted point maps, and $\mathcal{V}$ is the set of pairs $(i,t)$ in which point $i$ is visible in view $t$. 

\paragraph{Augmentation.}
Each training clip first passes through a model of the camera's exposure, which blurs each frame along its true optical flow over a random exposure time and applies to each frame a random gain in the range measured on clinical video. The photometric augmentations that follow are defocus blur, sharpening, sensor noise, vignetting, a flattening of the radial falloff, brightened shadows, overexposure with clipping, and changes of exposure and saturation.
Their ranges are set with reference to the noise and sharpness of \cvd and to the shadow level, radial falloff, and clipping of clinical video.
No geometric augmentation is applied.

\section{Fit and render}
\label{sec:supp-pbr}

This section describes how a generated video becomes a training clip.
We first give the image formation of the renderer, then the fit of the material to the generated video, and then the render of the training clip.

\paragraph{Image formation.}
The renderer models an endoscope with two light guides (the fiber outlets that illuminate the tissue), one on each side of the lens. Each light guide casts shadows and emits a beam whose intensity falls off with the square of the distance and as $\cos^m$ of the angle from the optical axis, where $m$ is the beam exponent. At a surface point $x$ with unit normal $n$, light guide $k$ at position $q_k$ gives the irradiance
\begin{equation}
E_k(x) = w_k\, I\, V_k(x)\, \frac{\cos^m\theta_k\,\max(n\cdot\ell_k, 0)}{\lVert q_k-x\rVert^2},
\label{eq:supp-irradiance}
\end{equation}
where $I$ is the intensity of the light, $w_k$ is the share of the intensity emitted by guide $k$, with $w_1+w_2=1$, $\ell_k$ is the unit direction from $x$ to the guide, $\theta_k$ is the angle between the optical axis and the direction from the guide to $x$, and $V_k(x)\in\{0,1\}$ is the visibility of the guide from $x$. Each guide is a small disk, and the renderer averages $E_k(x)$ over points $q_k$ spread over the disk.
Tissue reflects light through a diffuse term $f_d$ and a specular lobe $f_s$, so that the radiance toward the camera, in the unit direction $v$, is \begin{equation}
L(x) = \sum_{k=1}^{2} E_k(x)\,\bigl[f_d(\ell_k,v) + f_s(\ell_k,v)\bigr].
\label{eq:supp-radiance}
\end{equation}
The two terms are
\begin{align}
f_d(\ell,v) &= \rho\; \kappa(n\cdot\ell)\; \kappa(n\cdot v), \\
f_s(\ell,v) &= w_s\, \frac{F(\ell\cdot h)\, D_\alpha(n\cdot h)\, G(\ell,v)}{4\,(n\cdot\ell)\,(n\cdot v)},
\end{align}
where $\rho$ is the albedo, $\kappa$ is the angular factor of the diffuse term of a rough dielectric, tabulated from Mitsuba~3~\cite{jakob2022mitsuba3}, and $h$ is the unit vector halfway between $\ell$ and $v$. The specular lobe is that of Cook and Torrance~\cite{cooktorrance1982}, with the GGX distribution $D_\alpha$ of roughness $\alpha$ and its masking term $G$~\cite{walter2007ggx}, the Fresnel factor $F$ of water, and a specular weight $w_s$.
The renderer adds subsurface scattering, interreflection, and a fine surface relief that breaks up highlights, and it then applies the camera response.
In retroflexion scenes, the renderer also draws the shaft of the endoscope.

\paragraph{Material fit.}
The fit renders every second frame of a scene with the renderer itself, including subsurface scattering, interreflection, the relief, and the camera response, but with the two light guides replaced by a single point light at the camera. It adjusts the material until the render matches the generated video.
With the light at the camera, $\ell=v=h$, and Eq.~\ref{eq:supp-irradiance} becomes
\begin{equation}
E(x) = I\, \frac{\cos^m\theta\,(n\cdot v)}{d^2},
\label{eq:supp-fit-light}
\end{equation}
where $d$ is the distance of $x$ from the camera and $\theta$ is the angle between the viewing ray and the optical axis. The fit estimates a diffuse albedo $\rho$ on the surface mesh, together with exposure and color gains $g$ over the frames, by minimizing \begin{equation}
\begin{split}
\mathcal{E} ={}& \frac{1}{\lvert\mathcal{P}\rvert}\sum_{p\in\mathcal{P}\setminus\mathcal{H}} \psi\Bigl(\frac{\hat C_p-C_p}{0.02}\Bigr) + \mathcal{R}_{\mathrm{chroma}}(\rho) \\
& + \mathcal{R}_{\mathrm{bright}}(\rho) + \mathcal{R}_{\mathrm{smooth}}(\rho) + \mathcal{R}_{\mathrm{gain}}(g),
\end{split}
\label{eq:supp-fit-objective}
\end{equation}
where $\mathcal{P}$ is the set of fitted pixels, $\mathcal{H}$ holds the pixels of $\mathcal{P}$ on highlights of the generated video, $C_p$ and $\hat C_p$ are the colors of the generated video and of the render at pixel $p$, and $\psi$ is the Huber function, averaged over the three color channels.
The regularizers $\mathcal{R}_{\mathrm{chroma}}$, $\mathcal{R}_{\mathrm{bright}}$, and $\mathcal{R}_{\mathrm{smooth}}$ limit the shading absorbed into the albedo by acting on its chromaticity, brightness, and smoothness, and $\mathcal{R}_{\mathrm{gain}}$ acts on the magnitude of the gains and on their change over time.
Outside $\mathcal{E}$, the fit keeps the roughness and the relief fixed and sets the specular weight $w_s$ of each mesh vertex so that highlights are as frequent in its render as in the generated video.

\begin{figure*}[t]
\centering
\includegraphics[width=\textwidth]{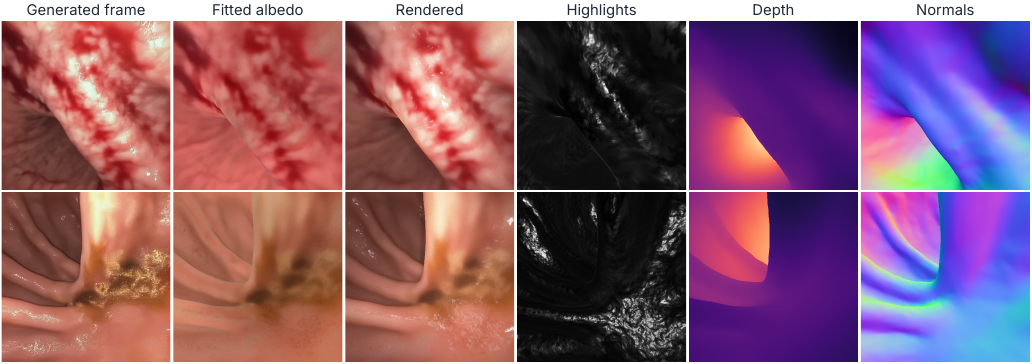} \caption{\textbf{Fit and render.} The fit recovers an albedo from a generated frame, and the render of the fitted material gives the training frame with its highlight, depth, and normal labels. Two training scenes, with depth and highlights displayed as in Fig.~\ref{fig:supp-corpus}.}
\label{fig:supp-fit-render}
\end{figure*}

\paragraph{Render.}
Each training clip is rendered once from its fitted material with the two light guides of Eqs.~\ref{eq:supp-irradiance} and~\ref{eq:supp-radiance}, under lighting and surface relief drawn once per scene (Table~\ref{tab:factors}). Figure~\ref{fig:supp-fit-render} shows the fit and the render of two scenes.

\begin{table}[t]
\centering
\caption{\textbf{Fit and render settings.} The material is fitted under a fixed light and rendered once under settings drawn per scene.} \label{tab:factors}
\scriptsize
\begin{tabular}{@{}lll@{}}
\toprule
Quantity & Fit & Render \\
\midrule
Diffuse albedo & estimated & as fitted \\
Specular weight & estimated & as fitted, times a random factor \\ Roughness & fixed & fixed \\ Light & point, at the camera & two guides, 2--3\,mm from the lens \\ Beam exponent $m$ & 1 & uniform on $[1, 4]$ \\ Surface relief & fixed & random slope and scale \\ Exposure & exposure, color gains & fitted exposure, rescaled \\ \bottomrule
\end{tabular}
\end{table}

\section{Corpus composition}
\label{sec:supp-coverage}

The corpus is composed to cover the geometry, camera motion, tissue motion, and image statistics of reference recordings, and further conditions beyond them, such as retroflexion and wide fields of view. A corpus planner measures these statistics on short spans of frames, both in the reference recordings and in candidate scenes, which are generated within preset ranges of the camera and deformation settings. A reference span is covered when the corpus holds a span with similar statistics, and the planner adds the candidates that most increase the share of covered reference spans.
The planner selects scenes separately on two disjoint sets of patients, so that the coverage holds on each. 

The references come from three sources.
From \cvd, the planner takes only the ground-truth geometry and cameras of 20 of the 22 rigid sequences. It compares the spread of the depth (the ratio of its 95th to its 5th percentile), the shares of near and far pixels, and the depth slope.
A near pixel is nearer than half the median depth of its frame, and a far pixel is farther than twice that median.
The depth slope is the log of the ratio between the median depth near the edge of the image and the median depth near its center, and it is negative when the camera looks down the lumen. In addition to these depth statistics, the planner compares the camera's translation, rotation, roll, and direction of travel, and the field of view.
Clinical recordings of EndoMapper and of a clinical archive supply image statistics such as brightness, color, and sharpness, together with the field of view, the rates of camera motion estimated from the video, and the slope of the depth predicted by \vggto. DEFCOL supplies the tissue motion, and the planner compares its magnitude, its components across and along the viewing ray, and the share of the motion that falls on co-visible pixels. A pixel of a frame is co-visible when its surface point is also visible in the first frame of the span.

\section{Datasets and protocol}
\label{sec:supp-datasets}

This section describes the evaluation.
We first describe each dataset and what we use from it, and then the protocol, with its windows, metrics, and baselines.

\subsection{Datasets}
\label{sec:supp-data}

\paragraph{Use of the evaluation data.}
No image of \cvd and no geometry of EndoMapper trains \ours. From \cvd, the corpus planner uses the geometry and camera statistics of 20 of the 22 rigid sequences as references (Sec.~\ref{sec:supp-coverage}), the noise and sharpening augmentations take their ranges from levels measured on its frames (Sec.~\ref{sec:supp-impl}), and three of the 22 sequences were used to monitor training. EndoMapper's real recordings are among the videos that trained the RGB adapter of the video generation model and among the planner's references. 

\paragraph{Deforming \cvd.}
In the 15 deforming videos of the second release (v2), a cuff deforms the phantom. The 9 videos with a moving camera have reference poses, and the 6 with a still camera are scored against a camera that does not move. 

\paragraph{\cvd screening videos.}
The screening videos have camera poses and no depth, and we evaluate them at a frame stride of 4. Unlike the registered sequences, the four videos of the first release (v1) are recorded with a hand-held colonoscope, with camera paths of 2.7 to 3.1\,m. The eight videos of v2 are withdrawals with camera paths of 5.1 to 8.8\,m, and the dataset's description of them lists water and debris on the lens, suction, and saturated frames. By our estimate from tracked image features, the poses of v2 are offset from the frames by up to nine frames, against up to three on the two videos of v1 that we measured. We apply no correction. 

\paragraph{EndoMapper.}
On the real videos (\texttt{Seq\_001} and \texttt{Seq\_002}), we score cameras against the dataset's COLMAP reconstructions, with the ATE in scene depths (the median depth of each reconstructed segment). The six simulated sequences of the dataset are one trajectory through one colon, rendered rigid and at five levels of tissue deformation. 

\paragraph{Porcine colon.}
We calibrated the colonoscope of the porcine videos from checkerboard images with a Kannala--Brandt fisheye model, with a held-out reprojection error of 0.72 pixels. Every frame is undistorted to a pinhole image before it is given to a model.

\paragraph{\pipeline test set.}
The test set is produced by the pipeline of the corpus, with the same video generation model, material fit, and renderer. One of its 18 patients is also RealSynCol's colon~7. We will release the \pipeline test set with its labels. 

\paragraph{SimCol3D.}
We use the official test split of SimCol3D, 9 simulated trajectories through 3 colon meshes, with camera poses and with depth stored at 8 bits, in steps of 0.78\,mm. 

\paragraph{RealSynCol.}
RealSynCol consists of 20 rendered videos with depth and pose ground truth, in which each of 10 CT colons is traversed in both directions. Each video covers 870 to 1,686\,mm of camera path. The colons come from CT scans of the ACRIN~6664 trial, from which \pipeline also draws its anatomy. We identify the shared patients by registering each RealSynCol colon surface to the CT meshes of \pipeline. Seven colons match training patients, and we evaluate the other three (colons 1, 6, and 7), which belong to two validation patients and one test patient. In the released files, depth is the distance along each ray, and the camera center is the negated stored translation. 

\paragraph{DEFCOL.}
We use 26 scenes of DEFCOL~\cite{defcol}, a subset of an initial release by its authors. Sec.~\ref{sec:supp-defcol} describes these scenes and gives the results on them.

\subsection{Protocol}
\label{sec:supp-protocol}

\begin{table}[t]
\centering
\caption{\textbf{Evaluation windows.}
The frame stride, the size, and the number of 32-view windows of each benchmark. Whole videos are chained from overlapping windows and have no window count.}
\label{tab:supp-strides}
\footnotesize
\setlength{\tabcolsep}{3pt}
\setlength{\extrarowheight}{0.5pt}
\begin{tabular}{@{}p{116pt}>{\centering\arraybackslash}p{\dimexpr(\linewidth-116pt-6\tabcolsep)*3/13\relax}>{\centering\arraybackslash}p{\dimexpr(\linewidth-116pt-6\tabcolsep)*6/13\relax}>{\centering\arraybackslash}p{\dimexpr(\linewidth-116pt-6\tabcolsep)*4/13\relax}@{}}
\toprule
\textbf{Benchmark} & \textbf{Stride} & \textbf{Size} & \textbf{Windows} \\
\midrule
\cvd, rigid & 4 & 22 sequences & 61 \\
\cvd, deforming, moving camera & 4 & 9 videos & 23 \\
\cvd, deforming, still camera & 4 & 6 videos & 18 \\
\cvd screening & 4 & 12 videos & -- \\
EndoMapper, real & 2 & 42 segments & 132 \\
EndoMapper, simulated & 2 & 6 sequences & 23 \\
SemiColon test set, rigid & 3 & 100 clips & 100 \\
SemiColon test set, deforming & 3 & 100 clips & 100 \\
SimCol3D & 1 & 9 trajectories & 276 \\
RealSynCol & 1 & 20 videos & -- \\
DEFCOL & 2 & 26 scenes & 26 \\
\bottomrule
\end{tabular}
\end{table}
 
\paragraph{Windows.}
Every model is evaluated on windows of 32 views taken at a fixed frame stride. Table~\ref{tab:supp-strides} gives the frame stride and the number of windows of each benchmark.

\paragraph{Metrics.}
The tables of the supplement use the units and the shading of Tables~\ref{tab:depth} and~\ref{tab:cameras}. ATE and the accuracy and completeness of the point cloud are in mm, RPE is in degrees, AUC is taken at $30^\circ$, and drift (Sec.~\ref{sec:supp-longtraj}) is in percent of the segment length. Green shading marks the best three values of each column, darkest for the best.
We also report depth aligned with one median scale for all windows of a sequence, in place of one per window, which penalizes a scale that changes between windows. We report a difference between \ours and another model (\ours minus the other model) with its 95\% interval in brackets, from a paired bootstrap over scenes. A scene is one sequence or video of \cvd or DEFCOL, one segment or simulated sequence of EndoMapper, one trajectory of SimCol3D, one patient of the \pipeline test set, or one colon of RealSynCol. 

\paragraph{Baselines.}
\label{sec:supp-baselines}
Every model runs with its released code and weights on the same undistorted frames, and models with a temporal state start from a fresh state in every window. ColonCrafter runs at 256 pixels, the image size of its training data, and Endo3R runs on square frames of 320 pixels. \vggto runs with its authors' benchmark checkpoint at 416 pixels, and MapAnything runs without its output masks. Table~\ref{tab:runtime} lists the input size of every model.
\stv's depth is scored on the pixels it marks as confident. Our runs of ColonCrafter and EndoStreamDepth, under the protocols of their papers, reproduce the published \absrel and \dthr of ColonCrafter on \cvd and the published SimCol3D error of EndoStreamDepth. We do not evaluate the concurrent SCOPE-4D~\cite{scope4d}, whose weights are not public. For Depth Anything~3 we use the Giant model, and neither the Large model nor $\pi^3$X (the successor of $\pi^3$) would rank first in any column of Tables~\ref{tab:depth} and~\ref{tab:cameras}. 

\section{Results per benchmark}
\label{sec:supp-results}

This section adds to the results of Tables~\ref{tab:depth} and~\ref{tab:cameras}.
On \cvd, we report further sequences, other alignments and strides, v1 and v2 separately, the focal length, and the deforming videos.
We then give further results on EndoMapper and SimCol3D, and the results on DEFCOL.

\subsection{\cvd}
\label{sec:supp-res-c3vd}
\label{sec:supp-c3vd-extended}

\begin{table*}[t]
\centering
\caption{\textbf{Further \cvd sequences.}
Depth, point-cloud, and camera metrics on the 32 rigid sequences of \cvd that are not among the 22 sequences of the main text (8 of v1 and 24 of v2, 81 windows of 32 views). \textsuperscript{\dag}Trained on \cvd.}
\label{tab:supp-c3vd-further}
\scriptsize
\setlength{\tabcolsep}{1pt}
\setlength{\extrarowheight}{0.5pt}
\begin{tabular}{@{}p{62pt}*{8}{>{\centering\arraybackslash}p{\dimexpr(\linewidth-62pt-16\tabcolsep)/8\relax}}@{}}
\toprule
 & \multicolumn{2}{c}{Depth} & \multicolumn{3}{c}{Point cloud} & \multicolumn{3}{c}{Cameras} \\
\cmidrule(lr){2-3}\cmidrule(lr){4-6}\cmidrule(lr){7-9}
\textbf{Method} & AbsRel\lowerbetter & $\delta_{1.25}$\higherbetter & Acc.\lowerbetter & Comp.\lowerbetter & F@1\higherbetter & ATE\lowerbetter & RPE\lowerbetter & AUC\higherbetter \\
\midrule
VGGT & 0.2203 & 0.6396 & 4.61 & 3.62 & 0.252 & 4.792 & 1.281 & 0.489 \\
\vggto & \cellcolor{ranktwo}0.0642 & \cellcolor{ranktwo}0.9654 & \cellcolor{rankthree}1.91 & \cellcolor{ranktwo}1.12 & \cellcolor{rankthree}0.530 & \cellcolor{rankthree}1.245 & 0.473 & \cellcolor{rankthree}0.754 \\
$\pi^3$ & 0.1128 & 0.8891 & 2.73 & 2.30 & 0.398 & 2.034 & 0.949 & 0.643 \\
MapAnything & 0.2425 & 0.5725 & 4.72 & 8.61 & 0.192 & 4.841 & 3.417 & 0.424 \\
Depth Anything~3 & 0.2126 & 0.6770 & 4.17 & 6.00 & 0.288 & 1.544 & 0.732 & 0.704 \\
\stv & 0.1074 & 0.8872 & 2.52 & 2.65 & 0.420 & 1.434 & \cellcolor{rankthree}0.468 & 0.717 \\
\dv & \cellcolor{rankthree}0.0704 & \cellcolor{rankthree}0.9440 & \cellcolor{ranktwo}1.41 & \cellcolor{rankthree}1.16 & \cellcolor{ranktwo}0.615 & \cellcolor{ranktwo}1.044 & \cellcolor{ranktwo}0.419 & \cellcolor{ranktwo}0.865 \\
\midrule
AF-SfMLearner & 0.2914 & 0.4979 & 5.44 & 8.69 & 0.167 & 3.426 & 0.469 & 0.524 \\
EndoDAC & 0.2184 & 0.6292 & 4.28 & 5.71 & 0.240 & 3.638 & 0.472 & 0.491 \\
EndoDAV & 0.2161 & 0.6328 & 4.62 & 6.17 & 0.218 & 6.274 & 0.500 & 0.095 \\
Endo3R\textsuperscript{\dag} & 0.1248 & 0.8480 & 2.87 & 2.20 & 0.373 & 7.741 & 2.637 & 0.247 \\
\midrule
ColonCrafter & 0.1035 & 0.8990 & -- & -- & -- & -- & -- & -- \\
EndoStreamDepth & 0.1298 & 0.8548 & -- & -- & -- & -- & -- & -- \\
\midrule
\textbf{\ours} & \cellcolor{rankone}\textbf{0.0323} & \cellcolor{rankone}\textbf{0.9916} & \cellcolor{rankone}\textbf{0.87} & \cellcolor{rankone}\textbf{0.60} & \cellcolor{rankone}\textbf{0.766} & \cellcolor{rankone}\textbf{0.453} & \cellcolor{rankone}\textbf{0.221} & \cellcolor{rankone}\textbf{0.902} \\
\bottomrule
\end{tabular}
\end{table*}
 
\paragraph{Monitoring sequences.}
On the 19 rigid \cvd sequences of Tables~\ref{tab:depth} and~\ref{tab:cameras} that were not used to monitor training (Sec.~\ref{sec:supp-data}), \ours is still the best model in every column. 

\paragraph{Further sequences.}
The 32 further rigid sequences of \cvd v1 and v2 in Table~\ref{tab:supp-c3vd-further} cover every colon segment and texture, and none of them informed training or the corpus. On these sequences, \ours has the best value in every column. Its \absrel is 0.0323 against 0.0642 for \vggto, the second-best model, and its ATE is 0.453\,mm against 1.044\,mm for pretrained \dv, which is second in that column. 

\paragraph{Alignment and stride.}
On the 22 sequences of the main text, \ours ranks first under every depth alignment and stride that we tested. \ours has the lowest \absrel when depth is aligned with one scale per frame, or with a scale and a shift in disparity per window or per frame. On the 16 sequences that are long enough for a 32-view window at stride 8, it has the best \absrel, \fone, ATE, and AUC at strides 2, 4, and 8. 

\paragraph{Releases.}
Among the 22 sequences, \ours has the best \absrel, \fone, ATE, and RPE on v1 and on v2. The depth scale of \ours varies more between the windows of a sequence on v2 than on v1. Aligning the depth of \ours with one scale per sequence in place of one per window raises its \absrel from 0.0416 to 0.0589 on v1 and from 0.0288 to 0.0976 on v2. 

\paragraph{Focal length.}
On the 22 sequences, the focal length that \ours estimates is 7\% shorter than the true focal length on average. Every baseline that estimates its intrinsics overestimates the focal length, by 21\% for Endo3R to 122\% for VGGT. 

\paragraph{Deforming videos.}
On the 9 deforming \cvd videos with a moving camera, \ours has the highest AUC of all models and a lower RPE than every generalist model ($0.482^\circ$ against $0.701^\circ$ for \vggto). Its ATE is higher than that of \vggto (1.609 against 1.375\,mm, difference \pdt{+0.234}{+0.014}{+0.419}). The self-supervised models EndoDAV, EndoDAC, and AF-SfMLearner have a lower RPE than \ours but a higher ATE. 

\subsection{Other benchmarks}
\label{sec:supp-res-other}

\paragraph{EndoMapper.}
On the real videos, \ours has the lowest RPE overall ($0.786^\circ$ against $0.973^\circ$ for Depth Anything~3, the second-best model) and on each of the two patients. Its ATE of 0.0408 scene depths is comparable to those of Depth Anything~3 (0.0377), \vggto, \stv, and pretrained \dv, and the other seven models that predict cameras have a higher ATE. On the simulated sequences, \ours has the lowest \absrel, 0.0408 against 0.0538 for \vggto. 

\paragraph{SimCol3D.}
EndoStreamDepth was trained on SimCol3D's training split. The \absrel of \ours is comparable to that of EndoStreamDepth (0.0242 against 0.0236, difference \pdt{+0.0006}{-0.0028}{+0.0041}). 

\subsection{DEFCOL}
\label{sec:supp-defcol}

\begin{table}[t]
\centering
\caption{\textbf{DEFCOL.}
The 26 scenes (22 deforming, 4 rigid) on their released frames.}
\label{tab:defcol}
\scriptsize
\setlength{\tabcolsep}{1pt}
\setlength{\extrarowheight}{0.5pt}
\begin{tabular}{@{}p{58pt}*{5}{>{\centering\arraybackslash}p{\dimexpr(\linewidth-58pt-10\tabcolsep)/5\relax}}@{}}
\toprule
\textbf{Method} & AbsRel\lowerbetter & $\delta_{1.25}$\higherbetter & ATE\lowerbetter & RPE\lowerbetter & AUC\higherbetter \\
\midrule
VGGT & 0.2509 & 0.5984 & 3.122 & 0.999 & 0.421 \\
\vggto & \cellcolor{ranktwo}0.1376 & \cellcolor{ranktwo}0.8299 & \cellcolor{ranktwo}1.489 & 0.498 & \cellcolor{ranktwo}0.577 \\
$\pi^3$ & 0.1823 & 0.7343 & \cellcolor{rankthree}1.730 & 0.633 & 0.540 \\
MapAnything & 0.2795 & 0.5329 & 4.930 & 2.006 & 0.286 \\
Depth Anything~3 & 0.2277 & 0.6446 & 1.869 & 0.766 & \cellcolor{rankthree}0.561 \\
\stv & 0.2310 & 0.6303 & 1.902 & 0.796 & 0.475 \\
\dv & 0.2143 & 0.6575 & 2.431 & 0.765 & 0.475 \\
\midrule
AF-SfMLearner & 0.3723 & 0.4018 & 3.398 & \cellcolor{rankthree}0.370 & 0.429 \\
EndoDAC & 0.3166 & 0.4722 & 3.031 & \cellcolor{ranktwo}0.344 & 0.423 \\
EndoDAV & 0.2859 & 0.4977 & 5.717 & \cellcolor{rankone}\textbf{0.331} & 0.118 \\
Endo3R & 0.2013 & 0.6804 & 7.200 & 2.615 & 0.199 \\
\midrule
ColonCrafter & \cellcolor{rankthree}0.1481 & \cellcolor{rankthree}0.7927 & -- & -- & -- \\
EndoStreamDepth & 0.2044 & 0.6694 & -- & -- & -- \\
\midrule
\textbf{\ours} & \cellcolor{rankone}\textbf{0.1085} & \cellcolor{rankone}\textbf{0.8856} & \cellcolor{rankone}\textbf{1.363} & 0.474 & \cellcolor{rankone}\textbf{0.619} \\
\bottomrule
\end{tabular}
\end{table}
 
Table~\ref{tab:defcol} gives the results on the 26 scenes of DEFCOL, 22 deforming and 4 rigid, on their released frames. These frames were generated by a depth-conditioned video model from the rendered depth and one real first frame, so the tissue in the frames does not follow the mesh ground truth point for point.
On the released frames, \ours has the lowest \absrel, 0.1085 against 0.1376 for \vggto. Its ATE is comparable to that of \vggto (1.363 against 1.489\,mm, difference \pdt{-0.126}{-0.307}{+0.067}). We also render each scene again with the renderer of \pipeline, at its released poses and with a material fitted to its released frames (Sec.~\ref{sec:supp-pbr}), and in these renders the pixels follow the mesh. On the 25 scenes where the material fit converged, we evaluate \ours, pretrained \dv, \vggto, \stv, and Endo3R. Of these five models, \ours has the lowest depth and camera errors, with an \absrel of 0.054 and an ATE of 0.576\,mm against 0.137 and 1.528\,mm for \vggto. 

\section{Whole videos}
\label{sec:supp-longtraj}
\label{sec:supp-res-longtraj}

\begin{table*}[t]
\centering
\caption{\textbf{Screening videos of both \cvd releases.}
\cvd v1 has 4 screening videos and \cvd v2 has 8. Windows: non-overlapping windows
of 32 views, each aligned on its own. Chained: the whole video chained from overlapping windows.
The last row is a straight line traversed at constant speed. Gray values are means over the videos
on which the model returned a result (\stv: 7 of the 8 v2 videos; MapAnything, chained: 4 of the
8) and are not ranked.
\textsuperscript{\dag}Trained on \cvd.}
\label{tab:supp-screening}
\scriptsize
\setlength{\tabcolsep}{1pt}
\setlength{\extrarowheight}{0.5pt}
\begin{tabular}{@{}p{66pt}*{12}{>{\centering\arraybackslash}p{\dimexpr(\linewidth-66pt-24\tabcolsep)/12\relax}}@{}}
\toprule
 & \multicolumn{9}{c}{32-view windows} & \multicolumn{3}{c}{Chained} \\
\cmidrule(lr){2-10}\cmidrule(lr){11-13}
 & \multicolumn{3}{c}{\textbf{\cvd v1}} & \multicolumn{3}{c}{\textbf{\cvd v2}} & \multicolumn{3}{c}{\textbf{Both}} & \multicolumn{1}{c}{\textbf{\cvd v1}} & \multicolumn{1}{c}{\textbf{\cvd v2}} & \multicolumn{1}{c}{\textbf{Both}} \\
\cmidrule(lr){2-4}\cmidrule(lr){5-7}\cmidrule(lr){8-10}\cmidrule(lr){11-11}\cmidrule(lr){12-12}\cmidrule(lr){13-13}
\textbf{Method} & ATE\lowerbetter & RPE\lowerbetter & AUC\higherbetter & ATE\lowerbetter & RPE\lowerbetter & AUC\higherbetter & ATE\lowerbetter & RPE\lowerbetter & AUC\higherbetter & ATE\lowerbetter & ATE\lowerbetter & ATE\lowerbetter \\
\midrule
VGGT & 5.58 & 2.99 & 0.189 & 7.05 & 5.63 & 0.110 & 6.56 & 4.75 & 0.136 & 79.7 & 113.7 & 102.3 \\
\vggto & 3.32 & \cellcolor{rankthree}2.21 & \cellcolor{rankthree}0.313 & \cellcolor{ranktwo}3.68 & \cellcolor{rankone}\textbf{3.33} & \cellcolor{ranktwo}0.355 & \cellcolor{ranktwo}3.56 & \cellcolor{rankone}\textbf{2.96} & \cellcolor{ranktwo}0.341 & \cellcolor{ranktwo}53.2 & 86.6 & \cellcolor{ranktwo}75.5 \\
$\pi^3$ & \cellcolor{rankthree}3.19 & 2.23 & 0.296 & 4.32 & 3.68 & 0.251 & \cellcolor{rankthree}3.94 & \cellcolor{rankthree}3.20 & 0.266 & 72.2 & 87.6 & 82.5 \\
MapAnything & 6.99 & 6.03 & 0.131 & 7.46 & 10.37 & 0.080 & 7.30 & 8.93 & 0.097 & 102.1 & \textcolor{gray}{117.6} & \textcolor{gray}{109.8} \\
Depth Anything~3 & 3.76 & 2.81 & 0.279 & \cellcolor{rankthree}4.25 & 4.06 & 0.263 & 4.09 & 3.64 & 0.268 & 107.4 & 102.6 & 104.2 \\
\stv & 3.90 & 2.39 & 0.287 & \textcolor{gray}{4.98} & \textcolor{gray}{4.56} & \textcolor{gray}{0.224} & \textcolor{gray}{4.59} & \textcolor{gray}{3.77} & \textcolor{gray}{0.247} & \cellcolor{rankthree}55.4 & \textcolor{gray}{105.7} & \textcolor{gray}{87.4} \\
\dv & \cellcolor{ranktwo}2.68 & \cellcolor{ranktwo}2.03 & \cellcolor{ranktwo}0.355 & 4.59 & 3.93 & \cellcolor{rankthree}0.289 & 3.95 & 3.29 & \cellcolor{rankthree}0.311 & 74.2 & 109.0 & 97.4 \\
\midrule
AF-SfMLearner & 6.43 & 4.22 & 0.095 & 6.61 & \cellcolor{ranktwo}3.61 & 0.060 & 6.55 & 3.81 & 0.071 & 85.6 & \cellcolor{ranktwo}85.6 & 85.6 \\
EndoDAC & 6.41 & 4.28 & 0.077 & 6.64 & 3.72 & 0.054 & 6.57 & 3.90 & 0.061 & 81.1 & \cellcolor{rankone}\textbf{79.4} & \cellcolor{rankthree}80.0 \\
EndoDAV & 6.62 & 4.38 & 0.036 & 6.72 & 3.78 & 0.028 & 6.68 & 3.98 & 0.031 & 98.3 & 103.5 & 101.7 \\
Endo3R\textsuperscript{\dag} & 7.06 & 4.51 & 0.089 & 7.14 & 5.13 & 0.073 & 7.11 & 4.92 & 0.078 & 119.3 & 101.8 & 107.6 \\
\midrule
\textbf{\ours} & \cellcolor{rankone}\textbf{2.16} & \cellcolor{rankone}\textbf{1.95} & \cellcolor{rankone}\textbf{0.403} & \cellcolor{rankone}\textbf{3.23} & \cellcolor{rankthree}3.64 & \cellcolor{rankone}\textbf{0.387} & \cellcolor{rankone}\textbf{2.87} & \cellcolor{ranktwo}3.08 & \cellcolor{rankone}\textbf{0.392} & \cellcolor{rankone}\textbf{45.8} & \cellcolor{rankthree}85.9 & \cellcolor{rankone}\textbf{72.5} \\
\midrule
\textcolor{gray}{Straight line} &  &  &  &  &  &  &  &  &  & \textcolor{gray}{104.7} & \textcolor{gray}{101.7} & \textcolor{gray}{102.7} \\
\bottomrule
\end{tabular}
\end{table*}
 
This section evaluates the camera trajectory of each model over whole videos, which are longer than one window.
We first describe how the windows of a video are chained.
We then report the results on the \cvd screening videos, within windows and over whole videos, and the whole-video results on RealSynCol.
Last, we examine the joins between windows.

\paragraph{Chaining.}
Every model is run on windows of 32 views that overlap by 12 views. Consecutive windows are joined by one similarity transform fitted to the point maps of their shared views, as in VGGT-Long~\cite{deng2025vggtlong} but without its loop closure and confidence weights.
The overlap and the joining of windows were chosen on RealSynCol videos of training patients. We report the ATE of each whole video after one similarity alignment. 

\paragraph{\cvd screening videos.}
\label{sec:supp-screening}
Table~\ref{tab:supp-screening} gives the results of the twelve models that predict cameras on the twelve screening videos, within non-overlapping windows of 32 views and over whole videos. Within windows, \ours has the lowest ATE on every video. On v1, its mean ATE is 2.16\,mm against 2.68\,mm for pretrained \dv, the second-best model, and on v2 it is 3.23\,mm against 3.68\,mm for \vggto, which is second there.
Over whole videos, the ATE of \ours is comparable to that of \vggto on v1 (45.8 against 53.2\,mm, difference \pdt{-7.4}{-16.9}{+1.1}) and on all twelve videos (72.5 against 75.5\,mm, difference \pdt{-3.0}{-10.8}{+4.1}). On v2, the whole-video ATEs of the models that return a result on every video range from 79.4\,mm for EndoDAC to 113.7\,mm for VGGT. This range contains the ATE of a straight line traversed at constant speed and aligned in the same way, 101.7\,mm (last row of Table~\ref{tab:supp-screening}). 

\begin{table}[t]
\centering
\caption{\textbf{Whole RealSynCol videos.}
The six videos of the three held-out colons, each chained from overlapping 32-view
windows, with the drifts defined in Sec.~\ref{sec:supp-longtraj}.}
\label{tab:longvideo}
\scriptsize
\setlength{\tabcolsep}{1pt}
\setlength{\extrarowheight}{0.5pt}
\begin{tabular}{@{}p{72pt}*{4}{>{\centering\arraybackslash}p{\dimexpr(\linewidth-72pt-8\tabcolsep)/4\relax}}@{}}
\toprule
\textbf{Method} & ATE\lowerbetter & Drift\lowerbetter & Rot.\,drift\lowerbetter & RPE\lowerbetter \\
\midrule
VGGT & 76.8 & 135.5 & 1.578 & 5.15 \\
\vggto & 56.7 & 68.1 & 0.712 & 6.25 \\
$\pi^3$ & 55.2 & 60.2 & 0.812 & 4.18 \\
MapAnything & 66.1 & 107.2 & 1.355 & 8.58 \\
Depth Anything~3 & \cellcolor{rankthree}51.9 & \cellcolor{rankthree}56.4 & \cellcolor{ranktwo}0.482 & \cellcolor{rankthree}2.96 \\
\stv & \cellcolor{ranktwo}47.0 & \cellcolor{ranktwo}47.4 & 0.739 & \cellcolor{ranktwo}2.61 \\
\dv & 65.9 & 80.1 & \cellcolor{rankthree}0.642 & 4.98 \\
\midrule
AF-SfMLearner & 72.0 & 86.4 & 2.026 & 5.00 \\
EndoDAC & 75.3 & 86.3 & 2.085 & 5.12 \\
EndoDAV & 77.7 & 107.1 & 2.148 & 5.22 \\
Endo3R & 88.5 & 165.1 & 1.900 & 7.99 \\
\midrule
\textbf{\ours} & \cellcolor{rankone}\textbf{11.9} & \cellcolor{rankone}\textbf{13.0} & \cellcolor{rankone}\textbf{0.065} & \cellcolor{rankone}\textbf{0.41} \\
\bottomrule
\end{tabular}
\end{table}
 
\begin{figure*}[t]
\centering
\includegraphics[width=\textwidth]{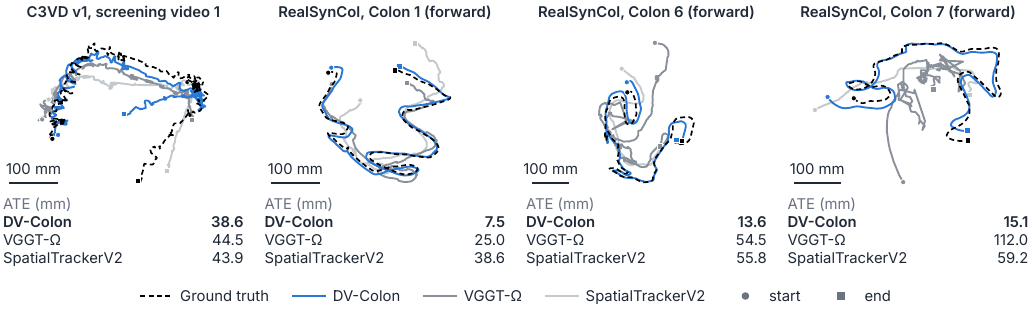} \caption{\textbf{Whole-video camera paths.}
The chained cameras of \ours stay closest to the true path. Camera paths of \ours, \vggto, and \stv after one similarity alignment, seen from above, on one \cvd screening video and three RealSynCol videos, with the ATE of each video in mm.}
\label{fig:longtraj}
\end{figure*}

\paragraph{RealSynCol.}
On RealSynCol, we also report the RPE and two drifts, both measured over path segments as in KITTI~\cite{geiger2012kitti}, here of 5 to 40\,mm. The drift is the translation error as a share of the segment length, and the rotation drift is the rotation error per mm of path, in degrees per mm.
On the three held-out colons, \ours has the best value in every column of Table~\ref{tab:longvideo}.
Its ATE of 11.9\,mm and drift of 13.0\% compare with 47.0\,mm and 47.4\% for \stv, the second-best model.
Figure~\ref{fig:longtraj} shows the camera paths on the first screening video of v1 and on three of the six RealSynCol videos.

\paragraph{Joins.}
The error of a chained video accumulates at the joins between windows. On the first screening video of v1, the ATE of \ours is 2.9\,mm when each window is aligned to the ground truth on its own, against 38.6\,mm for the whole chained video. Longer windows have fewer joins but larger errors inside each window. With windows of 128 views in place of 32, the ATE of \ours falls from 38.6 to 20.2\,mm on that video but rises to 26.3\,mm on RealSynCol. 

\section{Ablations}
\label{sec:supp-res-ablations}
\label{sec:supp-ablation}

\begin{table*}[t]
\centering
\caption{\textbf{Further ablations.}
Constant material: two models trained for 5,000 updates on the same 5,000 scenes, on the frames of \pipeline and on constant-material renders. Second backbone: \vggto as released, \vggto fine-tuned on \pipeline, and \ours.
In each group, the better of the two fine-tuned models is bold where the 95\% interval of their difference excludes zero.
ATE on EndoMapper is in scene depths.}
\label{tab:supp-ablations}
\scriptsize
\setlength{\tabcolsep}{1pt}
\setlength{\extrarowheight}{0.5pt}
\begin{tabular}{@{}p{60pt}>{\centering\arraybackslash}p{\dimexpr(\textwidth-60pt-0\dimexpr56pt\relax-30\tabcolsep)/15\relax}>{\centering\arraybackslash}p{\dimexpr(\textwidth-60pt-0\dimexpr56pt\relax-30\tabcolsep)/15\relax}>{\centering\arraybackslash}p{\dimexpr(\textwidth-60pt-0\dimexpr56pt\relax-30\tabcolsep)/15\relax}>{\centering\arraybackslash}p{\dimexpr(\textwidth-60pt-0\dimexpr56pt\relax-30\tabcolsep)/15\relax}>{\centering\arraybackslash}p{\dimexpr(\textwidth-60pt-0\dimexpr56pt\relax-30\tabcolsep)/15\relax}>{\centering\arraybackslash}p{\dimexpr(\textwidth-60pt-0\dimexpr56pt\relax-30\tabcolsep)/15\relax}>{\centering\arraybackslash}p{\dimexpr(\textwidth-60pt-0\dimexpr56pt\relax-30\tabcolsep)/15\relax}>{\centering\arraybackslash}p{\dimexpr(\textwidth-60pt-0\dimexpr56pt\relax-30\tabcolsep)/15\relax}>{\centering\arraybackslash}p{\dimexpr(\textwidth-60pt-0\dimexpr56pt\relax-30\tabcolsep)/15\relax}>{\centering\arraybackslash}p{\dimexpr(\textwidth-60pt-0\dimexpr56pt\relax-30\tabcolsep)/15\relax}>{\centering\arraybackslash}p{\dimexpr(\textwidth-60pt-0\dimexpr56pt\relax-30\tabcolsep)/15\relax}>{\centering\arraybackslash}p{\dimexpr(\textwidth-60pt-0\dimexpr56pt\relax-30\tabcolsep)/15\relax}>{\centering\arraybackslash}p{\dimexpr(\textwidth-60pt-0\dimexpr56pt\relax-30\tabcolsep)/15\relax}>{\centering\arraybackslash}p{\dimexpr(\textwidth-60pt-0\dimexpr56pt\relax-30\tabcolsep)/15\relax}>{\centering\arraybackslash}p{\dimexpr(\textwidth-60pt-0\dimexpr56pt\relax-30\tabcolsep)/15\relax}@{}}
\toprule
 & \multicolumn{3}{c}{Real rigid} & \multicolumn{2}{c}{Real deforming} & \multicolumn{2}{c}{Real patients} & \multicolumn{4}{c}{Synthetic rigid} & \multicolumn{4}{c}{Synthetic deforming} \\
\cmidrule(lr){2-4}\cmidrule(lr){5-6}\cmidrule(lr){7-8}\cmidrule(lr){9-12}\cmidrule(lr){13-16}
 & \multicolumn{3}{c}{\textbf{\cvd}} & \multicolumn{2}{c}{\textbf{\cvd}} & \multicolumn{2}{c}{\textbf{EndoMapper}} & \multicolumn{2}{c}{\textbf{\pipeline}} & \multicolumn{2}{c}{\textbf{SimCol3D}} & \multicolumn{2}{c}{\textbf{\pipeline}} & \multicolumn{2}{c}{\textbf{DEFCOL}} \\
\cmidrule(lr){2-4}\cmidrule(lr){5-6}\cmidrule(lr){7-8}\cmidrule(lr){9-10}\cmidrule(lr){11-12}\cmidrule(lr){13-14}\cmidrule(lr){15-16}
\textbf{Method} & AbsRel\lowerbetter & ATE\lowerbetter & RPE\lowerbetter & ATE\lowerbetter & AUC\higherbetter & ATE\lowerbetter & RPE\lowerbetter & AbsRel\lowerbetter & ATE\lowerbetter & AbsRel\lowerbetter & ATE\lowerbetter & AbsRel\lowerbetter & ATE\lowerbetter & AbsRel\lowerbetter & ATE\lowerbetter \\
\midrule
\multicolumn{16}{@{}l}{\textit{Constant material}} \\
\pipeline frames & \textbf{0.0370} & 0.314 & 0.181 & \textbf{1.576} & 0.518 & \textbf{0.0400} & \textbf{0.788} & \textbf{0.0204} & \textbf{0.060} & \textbf{0.0286} & \textbf{0.093} & \textbf{0.0482} & \textbf{0.541} & \textbf{0.1101} & 1.373 \\
Constant renders & 0.0422 & 0.342 & 0.225 & 2.063 & 0.529 & 0.0555 & 0.828 & 0.0481 & 0.111 & 0.0406 & 0.111 & 0.0870 & 0.621 & 0.1390 & 1.724 \\
\midrule
\multicolumn{16}{@{}l}{\textit{Second backbone}} \\
\vggto & 0.0696 & 0.899 & 0.335 & 1.375 & 0.509 & 0.0392 & 1.115 & 0.1397 & 0.501 & 0.0375 & 0.141 & 0.1687 & 0.967 & 0.1376 & 1.489 \\
\vggto fine-tuned & 0.0403 & 0.351 & 0.221 & 1.705 & 0.556 & \textbf{0.0350} & 0.827 & 0.0158 & 0.068 & 0.0284 & 0.123 & \textbf{0.0360} & 0.426 & \textbf{0.0975} & 1.064 \\
\textbf{\ours} & 0.0358 & 0.318 & \textbf{0.174} & 1.609 & 0.552 & 0.0408 & 0.786 & 0.0169 & \textbf{0.052} & \textbf{0.0242} & \textbf{0.088} & 0.0423 & 0.468 & 0.1085 & 1.363 \\
\bottomrule
\end{tabular}
\end{table*}
 
We add three ablations to those of Table~\ref{tab:ablation-summary}, replacing the fitted material with a constant one, varying the training length, and changing the backbone. Table~\ref{tab:supp-ablations} gives the results with the constant material and with the second backbone.

\paragraph{Constant material.}
We train two models from pretrained \dv for 5,000 updates on the same 5,000 scenes, with the same order, views, augmentations, and geometry labels. The first model is trained on the frames of \pipeline, and the second on frames rendered from the same scenes and lights with one constant material, whose albedo is the median of the fitted albedos. The model trained on \pipeline frames has the lower error in every column of real data in Table~\ref{tab:supp-ablations} except the ATE and RPE on \cvd and the AUC on the deforming \cvd videos, where the two models are comparable.
On the synthetic benchmarks, it has the lower depth error in every column, and the lower ATE except on DEFCOL, where the two models are comparable. The whole videos of the three held-out RealSynCol colons are not in the table, and on them the constant-material model has the lower ATE, 9.66 against 13.33\,mm.

\paragraph{Training length.}
We score \ours at earlier points of its training. Most of its gain in depth over pretrained \dv arrives in the first 1,000 updates, in which the \cvd \absrel falls from 0.0657 to 0.0381.
The \absrel then reaches 0.0358 at 10,000 updates.
On the rigid clips of the \pipeline test set, the \absrel falls from 0.0293 at 1,000 updates to 0.0169 at 10,000. 

\paragraph{Second backbone.}
\label{sec:supp-backbone}
We fine-tune a second backbone, \vggto, on the 25,000 \pipeline clips, starting from its released 512-pixel checkpoint. The fine-tuning uses the data order, schedule, added losses, and material heads of \ours, and the losses of \vggto weighted as in its release.
The \vggto row of Table~\ref{tab:supp-ablations} reports the 416-pixel benchmark checkpoint of Tables~\ref{tab:depth} and~\ref{tab:cameras}.
In Table~\ref{tab:supp-ablations}, fine-tuning lowers the depth error of \vggto on each of the five benchmarks with depth. It lowers the ATE in every column except that of the deforming \cvd videos, where the ATE rises from 1.375 to 1.705\,mm.
Against \ours, the fine-tuned \vggto is comparable in depth error and ATE on the real benchmarks of the table except EndoMapper, where the ATE of \ours is higher than that of the fine-tuned \vggto (0.0408 against 0.0350 scene depths, difference \pdt{+0.0058}{+0.0027}{+0.0092}). On \cvd, \ours has the lower RPE ($0.174^\circ$ against $0.221^\circ$). On the synthetic benchmarks of the table, the fine-tuned \vggto has the lower depth error on DEFCOL and on the deforming clips of the \pipeline test set. \ours has the lower depth error and ATE on SimCol3D and the lower ATE on the rigid clips of the \pipeline test set.

\section{Inference cost}
\label{sec:supp-runtime}

\begin{table}[t]
\centering
\caption{\textbf{Runtime and memory.}
One window of 32 views of \cvd on one H100 GPU, at each model's own input size
(Input, in pixels; one number is a square). Parameters are in millions, time in seconds, and
memory in GiB. Time is the median over 10 windows and includes the camera read-out;
memory is the peak allocated.}
\label{tab:runtime}
\footnotesize
\setlength{\tabcolsep}{2pt}
\setlength{\extrarowheight}{0.5pt}
\begin{tabular}{@{}p{64pt}*{4}{>{\centering\arraybackslash}p{\dimexpr(\linewidth-64pt-8\tabcolsep)/4\relax}}@{}}
\toprule
\textbf{Method} & Input & Params\lowerbetter & Time\lowerbetter & Memory\lowerbetter \\
\midrule
VGGT & 518 & 1,257 & 1.46 & 10.2 \\
\vggto & 416 & 1,144 & 0.47 & 7.6 \\
$\pi^3$ & 504 & 959 & 4.59 & 7.0 \\
MapAnything & 518 & 1,228 & 4.70 & 28.1 \\
Depth Anything~3 & 504 & 1,356 & 1.54 & 13.1 \\
\stv & 518 & 1,224 & 7.88 & 16.8 \\
\midrule
AF-SfMLearner & 256\,$\times$\,320 & 28 & 0.22 & 0.2 \\
EndoDAC & 224\,$\times$\,280 & 112 & 0.44 & 0.6 \\
EndoDAV & 224\,$\times$\,280 & 42 & 0.35 & 1.7 \\
Endo3R & 320 & 659 & 8.59 & 3.0 \\
\midrule
ColonCrafter & 256 & 2,261 & 0.88 & 6.0 \\
EndoStreamDepth & 476 & 353 & 0.83 & 2.5 \\
\midrule
\textbf{\ours} & 504 & 129 & 0.84 & 7.4 \\
\bottomrule
\end{tabular}
\end{table}
 
We measure the parameters, the inference time, and the peak GPU memory of each model on one window of 32 views (Table~\ref{tab:runtime}).
The time of each model runs from the call of the inference function of its release to the return of that function, and for $\pi^3$ and MapAnything it includes writing the views to image files and reading them back. \ours takes 0.84\,s and 7.4\,GiB per window. Of these 0.84\,s, the network itself takes 0.69\,s, of which the material heads take 0.17\,s. \ours has 129\,M parameters, against 959 to 1,356\,M for the six other generalist models of Table~\ref{tab:runtime}. Its material heads add 12\,M parameters to the 117\,M of pretrained \dv.
\vggto runs at 416 pixels in Table~\ref{tab:runtime}, but at 512 pixels, close to the 504 of \ours, its network takes about the same time per window as that of \ours (0.71 against 0.69\,s). For a window of 32 views, \ours uses two thirds of the operations of \vggto (103.9 against 154.6\,TFLOPs). 

\section{Tissue-motion evaluation}
\label{sec:supp-inv}

The tissue-motion evaluation reconstructs each test window from the depth and cameras of one model, which we call the initialization, and from point tracks.
A reconstruction is built in two stages.
The first stage builds the motion of the tissue and a surface mesh that follows it, from the depth, the cameras, and the tracks, without reading the images.
The second stage fits the appearance of the mesh to the images, with the geometry and the motion fixed.
We then compare the reconstruction with the ground truth.
This section describes the test windows, the two stages, and the metrics, and then gives the results with COLMAP and with the true inputs.

\paragraph{Test windows.}
The test data are 89 windows of 32 or 64 views, of which 37 come from the 22 \cvd sequences, 40 from deforming clips of the \pipeline test set (one window per clip), and 12 from RealSynCol colons 1, 6, and 7. The 40 clips are the first 40 deforming clips of the test set, in its stored order, that have a moving camera and a median tissue displacement of at least 0.5\,mm between the first view and the middle views of the window. For the metrics, the windows are grouped into the 42 scenes of the main text, one for each of the 22 \cvd sequences, the 17 test patients of the 40 clips, and the 3 RealSynCol colons.
In each window, every eighth view is held out, and the reconstruction is built from the other views, which we call the fitted views. We bring each initialization to millimeters by multiplying its depth and camera positions by one factor per window, the ratio of the median ground-truth depth to the median initial depth over the fitted views. 

\paragraph{Motion.}
The motion of the tissue comes from the point tracks.
AllTracker~\cite{alltracker}, used as released, tracks a grid of points from every fitted view through the other fitted views and does not see the held-out views. Each track is one node of a motion scaffold~\cite{mosca}. In every view $t$ that sees track $i$, the node has a 3D position $p_i(t)$, the tracked pixel lifted with the depth and the camera of that view,
\begin{equation}
p_i(t) = R_t\, D_t\bigl( u_i(t)\bigr)\, K^{-1}\tilde{u}_i(t) + c_t.
\label{eq:supp-node}
\end{equation}
Here $u_i(t)$ is the tracked pixel and $\tilde{u}_i(t)$ its homogeneous coordinates, $D_t$ is the depth map of the initialization, $K$ holds the intrinsics, and $R_t$ and $c_t$ are the rotation and the center of the camera that the initialization gives for view $t$.
A node is therefore a 3D trajectory over the views that see it, and the nodes together give the motion of the tissue.
No motion model is fitted to the depth or the images.
On a rigid scene the tissue does not move, so the motion of a node there measures the error of the depth, the cameras, and the tracks.

\paragraph{Surface.}
The surface is one mesh, defined in a rest state, a configuration of the tissue that does not depend on time.
The neighbors of a node are the 16 nodes that stay closest to it over the views that see both. In the rest state, each node has a fixed position, and the offset between two neighboring nodes is the offset observed in the views that see both.
Between the rest state and view $t$, node $j$ has a rigid motion $x\mapsto Q_j(t)\,x+\tau_j(t)$, with rotation $Q_j(t)$ and translation $\tau_j(t)$. The rotation is the rigid fit to the neighboring nodes seen in that view, and the translation is the one that takes the node's rest position to $p_j(t)$. A surface point is bound to a set $\mathcal{N}$ of four nodes, which are the four closest to the point among its nearest node and the neighbors of that node.
The binding has fixed weights $\omega_j$ that decrease with the distance of the point to each node~\cite{sumner2007embedded}.
A point at $x$ in the rest state is, at view $t$, at
\begin{align}
x_t &= \mathcal{B}\bigl(\{\hat\omega_j(t),\, Q_j(t),\, \tau_j(t)\}_{j\in\mathcal{N}}\bigr)\,x,
\label{eq:supp-binding} \\
\hat\omega_j(t) &= \frac{\omega_j\, o_j(t)}{\sum_{l\in\mathcal{N}} \omega_l\, o_l(t)},
\end{align}
where $\mathcal{B}$ blends the rigid motions of the nodes by dual quaternions~\cite{kavan2007skinning}, and $o_j(t)$ is 1 when the track of node $j$ is visible in view $t$ and 0 otherwise. Each pixel of the depth map of view $t$ is a surface point at the time of that view, and the inverse of the blended motion at view $t$ carries the point to the rest state.
The blended nodes are the four closest to the point among the node nearest to it of those seen in that view and the neighbors of that node, weighted by their distances to the point at view $t$.
The points of all fitted views, carried to the rest state, are fused into one mesh by screened Poisson reconstruction~\cite{kazhdan2013screened}. A part of the mesh that lies between a camera and the surface in its depth map is removed, because the view shows that space to be empty.

\paragraph{Mesh at a view.}
Eq.~\ref{eq:supp-binding} moves each vertex of the mesh from the rest state to the time of a view, following only the nodes whose tracks are visible in that view.
We call a vertex placed at a view when at least one node of its set $\mathcal{N}$ is visible in that view.
A vertex that shares a face with a placed vertex is also placed and follows the motion of that vertex. Held-out views have no tracks, so when a held-out view lies between two fitted views, a node seen in either of them takes the linear interpolation in time of its motion at those two views, and $o_j$ is 1 for these nodes.
A rigid scene runs through the same steps with the same settings.

\paragraph{Appearance.}
The second stage estimates the albedo, roughness, and specular weight of each face, the intensity and beam exponent of a single light at the camera, the strength of subsurface scattering, and an exposure per view. The fit runs for 8,000 steps under the image formation of the material fit of \pipeline (Sec.~\ref{sec:supp-pbr}).
Each rendered view draws the placed part of the mesh first and fills the pixels that this part leaves empty with the remainder of the mesh. A face that no fitted view observes takes its albedo from the observed faces around it. Initialized from \ours, the second stage takes a median of 607\,s per window on one H100 GPU. 

\paragraph{Image and depth metrics.}
The image and depth metrics are computed on the held-out views between two fitted views, which leaves out the last view of a window.
Each held-out view is rendered with the camera that the initialization gives for that view. The PSNR is computed for each view over the pixels whose true surface point is seen by at least one fitted view, and then averaged over the views of a window.
Among these pixels, a pixel that the render leaves empty counts as an error.
The depth error is the RMSE between the rendered depth and the true depth over the pixels that the render covers, away from the discontinuities of the true depth. The pixels that the render leaves empty have no depth, and the PSNR charges them.

\begin{figure*}[t]
\centering
\includegraphics[width=\textwidth]{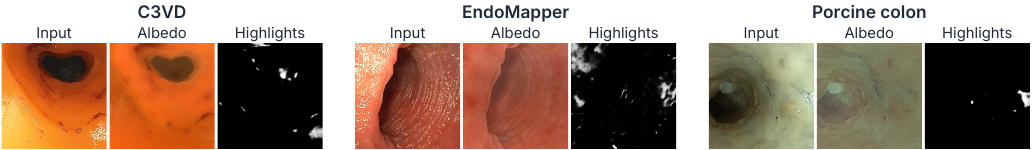}\\[-0.1pt] \includegraphics[width=\textwidth,trim=0 0 0 21pt,clip]{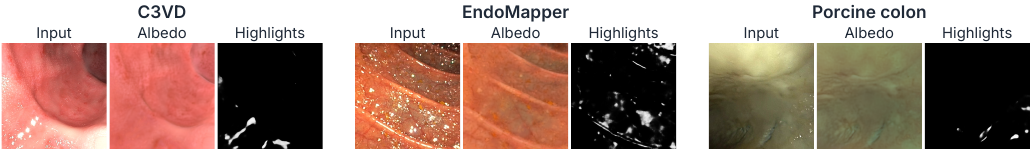}
\caption{\textbf{Further material predictions.} The predicted albedo removes the highlights and most of the illumination falloff of the input, on two further frames of \cvd, of EndoMapper, and of the porcine colon.}
\label{fig:supp-materials}
\end{figure*}

\paragraph{Motion metrics.}
The tissue-motion error is computed on the deforming clips. A surface point is sampled in a fitted view $t_1$ and scored at every other fitted view $t_2$ in which the true point is visible and the mesh is placed.
Let $X_t$ be the position of the point on the reconstructed mesh at view $t$, in the coordinates of the camera that the initialization gives for view $t$, and $X^\ast_t$ its true position, in the coordinates of the true camera of view $t$. The recovered and the true motion between the two views are
\begin{equation}
\Delta = \gamma\,(X_{t_2}-X_{t_1}), \qquad \Delta^\ast = X^\ast_{t_2}-X^\ast_{t_1},
\label{eq:supp-motion}
\end{equation}
where the scale $\gamma$, one per clip, is the ratio of the median of $\lVert X^\ast_t\rVert$ to the median of $\lVert X_t\rVert$, a global scale alignment in the manner of TAPVid-3D~\cite{koppula2024tapvid3d}.
The tissue-motion error $e$ is the RMSE of $\Delta-\Delta^\ast$ over the $N$ scored triples of a point and two views,
\begin{equation}
e = \Bigl(\frac{1}{N}\sum \lVert\Delta-\Delta^\ast\rVert^2\Bigr)^{1/2}.
\end{equation}
In the main text, the prediction of no motion assumes still tissue seen by the true cameras, so its error at each triple is the norm of the true displacement of the tissue.
On a rigid scene, the false motion is the 99th percentile of the distance of node $i$ from its mean position, taken over the nodes $i$ and the fitted views $t\in\mathcal{F}_i$ that see node $i$, \begin{equation}
\mathrm{P}_{99}\;\Bigl\lVert\,p_i(t)-\frac{1}{\lvert\mathcal{F}_i\rvert}\sum_{t'\in\mathcal{F}_i}p_i(t')\Bigr\rVert.
\end{equation}
Every metric is computed per window, reduced to the median over the windows of each scene, and averaged over scenes. 

\paragraph{COLMAP and true inputs.}
COLMAP returns dense depth on 28 of the 49 rigid windows. On the 10 RealSynCol windows among them, the reconstruction from COLMAP has a lower median absolute depth error than that from \ours (0.23 against 0.45\,mm), but its depth error, which is an RMSE, is higher (2.60 against 1.59\,mm). With the true depth, cameras, and tracks, the depth error is 0.18\,mm on the deforming clips and 0.10\,mm on RealSynCol. On \cvd, the PSNR from the true inputs is 0.73\,dB above that from \ours. Over the windows initialized from \ours, \vggto, and COLMAP, the depth error of a reconstruction follows the depth error of its initialization, with a rank correlation of 0.70 (95\% interval [0.56, 0.82]). 

\section{Materials}
\label{sec:supp-materials}

We evaluate the two material predictions of \ours separately.
Real video has no ground-truth albedo, so we measure the illumination falloff that remains in the predicted albedo on \cvd.
The highlight map is scored against the highlight labels of the \pipeline test set.
Figure~\ref{fig:supp-materials} shows both predictions on further real frames.

\begin{table*}[t]
\centering
\caption{\textbf{Realism.}
KID and FID of each source against held-out real colonoscopy. The 95\% intervals
come from a bootstrap over the groups, which are trajectories for SimCol3D, colons for
RealSynCol, patients for the generated video and \pipeline, and recordings for the real frames.
Real vs.\ real compares two halves of the real reference.}
\label{tab:supp-realism}
\scriptsize
\setlength{\tabcolsep}{2pt}
\setlength{\extrarowheight}{0.5pt}
\begin{tabular}{@{}p{80pt}>{\centering\arraybackslash}p{\dimexpr(\linewidth-80pt-10\tabcolsep)*2/16\relax}>{\centering\arraybackslash}p{\dimexpr(\linewidth-80pt-10\tabcolsep)*2/16\relax}>{\centering\arraybackslash}p{\dimexpr(\linewidth-80pt-10\tabcolsep)*5/16\relax}>{\centering\arraybackslash}p{\dimexpr(\linewidth-80pt-10\tabcolsep)*2/16\relax}>{\centering\arraybackslash}p{\dimexpr(\linewidth-80pt-10\tabcolsep)*5/16\relax}@{}}
\toprule
\textbf{Source} & Frames & Groups & KID [95\%]\lowerbetter & FID\lowerbetter & \pipeline minus row \\
\midrule
SimCol3D & 1,026 & 9 & $0.1846$\,{\scriptsize[$0.1728$,\,$0.2060$]} & 221.9 & \pd{-0.102}{-0.123}{-0.084} \\
RealSynCol & 1,030 & 10 & $0.1992$\,{\scriptsize[$0.1903$,\,$0.2172$]} & 224.9 & \pd{-0.117}{-0.136}{-0.100} \\
Generated video & 1,027 & 79 & $0.0708$\,{\scriptsize[$0.0638$,\,$0.0842$]} & 119.3 & \pd{+0.012}{+0.006}{+0.017} \\
\pipeline & 1,027 & 79 & $0.0824$\,{\scriptsize[$0.0749$,\,$0.0959$]} & 130.7 & -- \\
\midrule
Real vs.\ real & 528/528 & 44/44 & $0.0034$ & 82.7 & -- \\
\bottomrule
\end{tabular}
\end{table*}
 
\paragraph{Albedo.}
An albedo without shading does not depend on the distance from the camera, whereas the image darkens with distance.
We measure the falloff left in the predicted albedo on the 37 \cvd windows of the tissue-motion evaluation (Sec.~\ref{sec:supp-inv}), which cover the 22 sequences of the main text. The measure is the slope $\beta$ of the linear fit
\begin{equation}
\log Y = a_t + \beta\,\log d + \eta\,\log\lvert n\cdot v\rvert,
\end{equation}
where $Y$ is the luminance of a pixel in the predicted albedo or in the input frame, $d$ is the true distance from the camera to the surface at that pixel, $n$ is the true surface normal, $v$ is the direction to the camera, $\eta$ is the coefficient of this incidence term, and $a_t$ is an intercept per view $t$.
One fit pools the views of a window, the slope of a sequence is the mean over its windows, and we report the mean over the 22 sequences.
The slope is 0 when no falloff is left and $-2$ for an inverse-square falloff.
The albedo of \ours has a slope of $-0.217$, against $-1.576$ for the input frame linearized with a gamma of 2.2. Its slope is nearer zero than that of the input frame on all 22 sequences.

\paragraph{Highlights.}
The highlight label of a pixel is the share of its luminance due to specular reflection (Sec.~\ref{sec:supp-impl}), and a pixel is a highlight when its label exceeds 0.3. For the test clips, these labels are written out by rendering each clip again.
We compute the AUROC of the predicted highlight map against these highlights on each of the 200 clips of the \pipeline test set and average over clips. The AUROC is 0.984 on both the rigid and the deforming clips. 

\section{Appearance gap}
\label{sec:supp-limitations}

This section measures how close the frames of \pipeline are to real colonoscopy, how much accuracy \ours loses between such frames and real ones, and which components of the image are responsible.

\begin{figure}[t]
\centering
\includegraphics[width=\columnwidth]{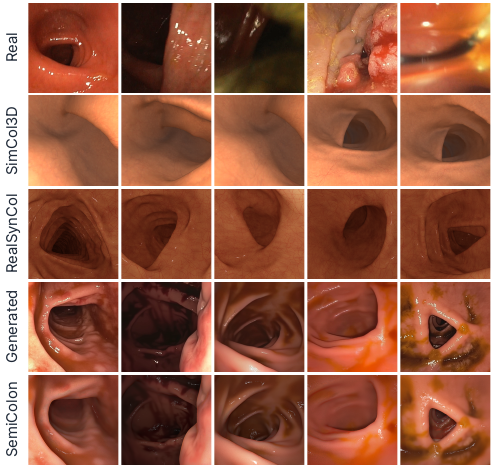} \caption{\textbf{Realism.} The frames of \pipeline keep the appearance of the generated video and are closer to real colonoscopy than those of SimCol3D and RealSynCol. Five frames of each source, the real frames from EndoMapper; the generated and \pipeline rows show the same frames before and after re-rendering.}
\label{fig:supp-realism}
\end{figure}

\paragraph{Realism.}
We compare frames of \pipeline, of the generated video to which its material was fitted, of SimCol3D, and of RealSynCol with held-out real colonoscopy (Table~\ref{tab:supp-realism}). Our measure of closeness is the kernel inception distance (KID)~\cite{binkowski2018kid}, a distance between the Inception features of two sets of images, and we report the Fr\'echet inception distance (FID)~\cite{heusel2017fid} beside it. The real reference has 1,056 frames from 88 recordings of EndoMapper and of a clinical archive, and none of these recordings is in the training data of the two adapters of the video generation model. The frames of \pipeline are closer to real colonoscopy than those of SimCol3D and RealSynCol, with a KID of 0.082 against 0.185 and 0.199. With a KID of 0.071, the generated video to which the material was fitted is closer still, so re-rendering raises the KID by 0.012 [0.006, 0.017].
Figure~\ref{fig:supp-realism} shows five frames of each source. 

\paragraph{Renders and real frames.}
We pass the true geometry and cameras of the three \cvd sequences used to monitor training (Sec.~\ref{sec:supp-data}) through \pipeline, which gives renders of the same scenes and camera paths with the appearance of the corpus. The \absrel of \ours is 0.0451 on the real frames and 0.0246 on the renders.
Pretrained \dv, which was not trained on \pipeline clips, is less accurate on the renders than on the real frames (0.1803 against 0.1168).

\paragraph{Components of the gap.}
We then isolate the components of the image behind the gap between real frames and renders, on the four \cvd windows that the main text renders again with \pipeline.
For each window, we fit the material of \pipeline (Sec.~\ref{sec:supp-pbr}) to the real frames, on a mesh fused from the true depth and cameras, and render the window.
The \absrel of \ours is 0.0216 on the renders and 0.0323 on the real frames.
We split the difference between a real frame and its render into a low-frequency component (color, exposure, and smoothly varying shading), the fine texture outside the predicted highlights, and the highlights.
Added to the render one at a time, the low-frequency component raises the \absrel of \ours to 0.0335, the fine texture to 0.0352, and the highlights to 0.0246.
Either the low-frequency component or the fine texture, added by itself, thus returns the error to that of the real frames, and the highlights account for about a quarter of the gap.

\end{document}